\documentclass[preprint,12pt]{elsarticle}

\usepackage[utf8]{inputenc}
\usepackage[margin=1in]{geometry}
\usepackage{url}
\usepackage{booktabs}
\usepackage{amsfonts,amsmath,amssymb}
\usepackage{nicefrac}
\usepackage{microtype}
\usepackage{xcolor}
\usepackage{graphicx}
\usepackage[hidelinks]{hyperref}

\journal{Neurocomputing}
\makeatletter
\renewcommand\paragraph{\@startsection{paragraph}{4}{\z@}{1.5ex plus .5ex minus .2ex}{-1em}{\normalfont\normalsize\bfseries}}
\makeatother

\begin{document}

\begin{frontmatter}

\title{RLVR Makes Old Answers More Common on MATH-Perturb but Not on New Problems}

\author{Mao Li\corref{cor1}}
\ead{maoli67660@gmail.com}
\cortext[cor1]{Corresponding author.}
\affiliation{organization={Independent Researcher},
            city={Manchester},
            country={United Kingdom}}

\begin{abstract}
Reinforcement learning with verifiable rewards (RLVR) improves the mathematical reasoning of language models, but may not remove all errors equally. This paper studies one error: giving the answer of a well-known original problem (the \emph{old answer}) after a modification has changed the correct answer. On MATH-Perturb, which has two modified versions of each of 279 hard MATH problems, we compare six public pairs of a base model and an RLVR model trained from it. The \emph{RLVR ratio} of an answer is the number of times the RLVR model gives the answer divided by the number of times the base model gives it. On MATH-Perturb, the old answer has an RLVR ratio of 1.21 (95\% CI 1.07--1.35). The RLVR ratio of the most common other wrong answer is 0.84. The RLVR ratio of the answer to the other modified version, which no model can have seen in pretraining, is 0.98. Our own RLVR training of Qwen2.5-1.5B reproduces the rise of the old answer, also without training problems that resemble MATH-Perturb problems; training with a random reward does not. On 260 newly written problems, the old answer has an RLVR ratio of 0.68, compared with 1.21 on MATH-Perturb. Because the new problems also differ from MATH in source and style, the cause of this difference is not identified. Tests of RLVR on modified problems should therefore compare the old answer with other wrong answers and include newly written problems. We release the 260 problems and the programs that compute their answers.
\end{abstract}

\begin{keyword}
reinforcement learning \sep verifiable rewards \sep language models \sep mathematical reasoning \sep benchmark contamination \sep evaluation
\end{keyword}

\end{frontmatter}

\section{Introduction}

Reinforcement learning with verifiable rewards (RLVR) rewards a language model only when its final answer is correct. It is the recipe behind recent ``zero-RL'' reasoning models \citep{shao2024deepseekmath,deepseek2025r1,zeng2025simplerl,liu2025understanding,hu2025orz}, and it substantially improves math performance. Yet RLVR appears mainly to amplify what the base model already does rather than teach it new skills \citep{yue2025does,zhao2025echo,cui2025entropy}, and part of its gain on math benchmarks comes from problems the base model saw during pretraining \citep{shao2025spurious,wu2025reasoning,spuriousparadox2026}. If RLVR amplifies what the base model has seen, it may also make the base model's answers to problems it has seen more common, even when the problem has changed and the answer is no longer correct.

We test this with modified problems. A MATH problem asks for the number of ordered pairs of positive integers $(a,b)$ with $a+b=1000$ such that neither $a$ nor $b$ has a zero digit; the answer is 738. MATH-Perturb \citep{huang2025mathperturb} changes 1000 to 999, which changes the answer to 656. Before RLVR, Qwen2.5-7B answers 738 in 9 of 16 samples; after RLVR with the SimpleRL-Zoo recipe \citep{zeng2025simplerl}, the RLVR model does so in 14 of 16. The model gives the answer to the original problem instead of the correct answer to the modified problem; we refer to the answer to the original problem as the \emph{old answer}. The model does read the change. In 12 of these 14 responses, the model writes a correct program for $a+b=999$ but does not run it; it states that the program prints 738, not 656, and gives 738 as its answer. Prior work has shown that models give old answers \citep{huang2025mathperturb,yan2025recitation,wu2023reasoning}, but it compared different models and did not ask whether RLVR training itself makes them more or less common. For any answer, we call the number of times the RLVR model gives it, divided by the number of times the base model gives it, the answer's \emph{RLVR ratio}; in this example, the old answer's RLVR ratio is 14/9, about 1.56. This example is extreme; averaged over six public model pairs, the old answer's RLVR ratio is 1.21 (Section~\ref{sec:public}).

We use MATH-Perturb. It takes 279 hard problems from MATH and writes two modified versions of each original problem, both with new answers. In the simple version, the original solution method still works; in the hard version, it does not. We use six public pairs of models. In each pair, other researchers trained an RLVR model from a base model on a set of math problems and released both models (Section~\ref{sec:setup}). These training sets do not contain the modified versions, but some contain the original problems; removing the original problems does not change our results (Section~\ref{sec:causal}). Each model answers each modified version 16 times, and we count how often each model gives the old answer.

The old answer is one type of wrong answer. Does RLVR make only the old answer more common, or does it also increase the frequency of other types of wrong answers? To examine whether this effect is specific to the old answer, we compare its RLVR ratio with those of three other types of wrong answers:
\begin{itemize}
\item (i) the \emph{most common wrong answer}: the wrong answer other than the old answer that the base model gives most often;
\item (ii) the \emph{equally common wrong answers}: wrong answers that the base model gives exactly as often as the old answer;
\item (iii) the \emph{sibling answer}: the answer of the other modified version of the same original problem.
\end{itemize}
(i) Does the error that the base model makes most often also become more common? The RLVR ratio of the most common wrong answer is 0.84, so it becomes less common.
(ii) The most common wrong answer is usually far more frequent than the old answer, and RLVR may remove frequent errors faster. Do wrong answers that start out exactly as frequent as the old answer also become more common? The RLVR ratio of equally common wrong answers is 0.89, so they become slightly less common or stay about as common.
(iii) Does the answer of a slightly different problem, one that no model can have seen, also become more common? The sibling answer is such an answer: the modified versions were published after all our base models were trained. The RLVR ratio of the sibling answer is 0.98, so it does not. However, the difference in RLVR ratios between the old answer and the sibling answer is no longer statistically significant after correcting for multiple comparisons.
So the evidence that RLVR treats the old answer differently from these wrong answers rests mainly on comparisons (i) and (ii). The answers to (i) and (ii) depend on how the final answer is read from each response (Appendix~\ref{app:extract}); the answer to (iii) does not.

The six public pairs differ in more than RLVR: they start from different base models and use different training problems and settings. To change one thing at a time, we run RLVR ourselves on Qwen2.5-1.5B, a smaller base model that is not among the six pairs, with SimpleRL-Zoo, the same recipe as four of the six pairs (Section~\ref{sec:causal}). We conduct two training runs using the original recipe and two using the recipe with closely matching training problems removed. We also conduct one training run using random rewards. For each experimental setting, we report the RLVR ratios averaged across all checkpoints from training step 40 onwards. We ask three questions.
First, does the RLVR model we train also give the old answer more often? Yes. The old answer's RLVR ratio is 1.66, the RLVR ratio of the most common wrong answer is 0.61, and the RLVR ratio of the sibling answer is 1.08.
Second, does RLVR need to train on the original problems? No. We remove from the training problems the 257 that closely match an original problem or a modified version. The old answer's RLVR ratio is then 1.64, and the RLVR ratio of the most common wrong answer is 0.62.
Third, does RLVR still make the old answer more common when the reward is given at random? No. With a reward that ignores whether the answer is correct, the old answer's RLVR ratio is 1.00.

Is this a property of RLVR on any modified problem, or only on MATH-Perturb? The question matters because the original problems of MATH-Perturb are well known, and the base models have probably seen them in pretraining. We therefore wrote 260 new problems, each with one modified version that changes a number or a condition but keeps the solution method, as in the simple versions of MATH-Perturb (Section~\ref{sec:fresh}). No model can have seen the 260 newly written problems. We give them, without any further training, to the six public pairs and to our own pair, and compute the old answer's RLVR ratio as before. Averaged over the seven pairs, the old answer's RLVR ratio on the 260 newly written problems is 0.68: the old answer does not become more common. On the simple versions of MATH-Perturb, the same seven pairs (six public pairs and one that we trained ourselves) give 1.17. The difference between 0.68 and 1.17 is significant, also after matching the two sets of problems in terms of difficulty, as measured by base model accuracy. The effect is therefore not a property of RLVR on any modified problem; it depends on something about the MATH-Perturb problems. We cannot tell what. The models may have seen the original problems, but the 260 newly written problems also differ from MATH in source and style: they were written with a language model, whereas MATH problems come from math competitions.

Why does RLVR make the old answer more common on the MATH-Perturb problems? One possibility is that the RLVR model simply recalls the answer of the original problem without reading the modified version. This is not the case. In 94--96\% of the responses that give the old answer, the model uses words that occur only in the modified version. In the 738 example, the model writes a correct program for $a+b=999$, but still gives 738, the old answer. We also use Min-K\% \citep{shi2023detecting} to estimate each base model's familiarity with the 278 original problems underlying MATH-Perturb. This method measures the model's ability to predict the least predictable words in a text, with higher scores suggesting greater familiarity. If the RLVR model recalled the answers of original problems, the old answer should become more common on the original problems that the base model finds most familiar. It does not: the old answer's RLVR ratio is about the same on the most familiar third of the original problems as on the least familiar third. Why RLVR makes the old answer more common on the MATH-Perturb problems therefore remains open (Section~\ref{sec:mechanism}); Section~\ref{sec:conclusion} discusses explanations that we cannot rule out.

The contribution of this work is threefold. (1) A way to measure whether RLVR treats the old answer differently from other wrong answers: we compute the RLVR ratio of the old answer and compare it with the RLVR ratios of the most common wrong answer, equally common wrong answers and the sibling answer (Section~\ref{sec:setup}). (2) On MATH-Perturb, both over six public pairs and in our own training, RLVR makes the old answer more common, while the most common wrong answer becomes less common and the sibling answer stays about as common (Sections~\ref{sec:public} and~\ref{sec:causal}). (3) We release the 260 newly written problems, each with a modified version, together with the programs that compute the answers of the problems and of the modified versions, and show that on the 260 newly written problems the old answer does not become more common (Section~\ref{sec:fresh}). Together, these results bear on how RLVR is evaluated: they show that a benchmark built from modified versions of well-known problems can show effects of RLVR that newly written problems do not, and they give a procedure and a set of new problems for checking this.

These results have one lesson for evaluating RLVR: a test built from modified versions of well-known problems can show effects of RLVR that do not appear on newly written problems. The old answer is one example: on MATH-Perturb, RLVR makes the old answer more common; on the 260 newly written problems, it does not. Tests of RLVR on modified problems should therefore (1) count how often the old answer appears before and after RLVR, (2) compare the RLVR ratio of the old answer with the RLVR ratios of other wrong answers, and (3) include newly written problems.

\section{Setup}
\label{sec:setup}

\paragraph{Models.} We compare base models with RLVR models trained directly from them, without supervised fine-tuning in between. We use six such public pairs from three recipes: SimpleRL-Zoo \citep{zeng2025simplerl} on Qwen2.5-Math-7B, Qwen2.5-7B, Llama-3.1-8B and DeepSeek-Math-7B; Oat-Zero \citep{liu2025understanding} on Qwen2.5-Math-7B; and Open-Reasoner-Zero (ORZ) \citep{hu2025orz} on Qwen2.5-7B. To check larger models, we add two more SimpleRL-Zoo pairs, on Qwen2.5-14B and Qwen2.5-32B, so that we use 6+2 public pairs; the two larger pairs are not included in the pooled results. In Section~\ref{sec:causal} we also run RLVR ourselves on Qwen2.5-1.5B. Each base model is prompted with the template its RLVR model was trained with, that is, the fixed text placed around each question. Four of the six pairs share one recipe and several share a base model, so our pooled results describe these pairs, not RLVR in general. Training data and other details are in Appendix~\ref{app:details}.

\paragraph{Problems.} MATH-Perturb \citep{huang2025mathperturb} takes 279 hard (level-5) MATH problems \citep{hendrycks2021math} and writes two modified versions of each, both with new answers: the \emph{simple version} keeps the solution method (MATH-P-Simple) and the \emph{hard version} needs a different method (MATH-P-Hard). The release does not include the original problems, so we recover them from MATH by fuzzy matching, which succeeds for 278 of the 279. For each modified version, the \emph{old answer} is the answer of its original problem, and the \emph{sibling answer} is the answer of the other modified version of the same original problem.

\paragraph{Sampling.} Each model answers each original problem and each modified version 16 times, at temperature 0.6. We read the final answer from each response with the rules of SimpleRL-Zoo's evaluation code \citep{simplerlcode}. Because some base models rarely write their final answer in a box (\verb|\boxed{}|) while their RLVR models do, Appendix~\ref{app:extract} repeats the analyses with other rules for reading the final answer.

\paragraph{What we measure.} For any answer, we call the number of times the RLVR model gives it, divided by the number of times the base model gives it, the answer's \emph{RLVR ratio}. Both models answer the same modified versions 16 times each, and both counts are taken over all of these responses. An RLVR ratio above 1 means that RLVR makes the answer more common; below 1, less common.

The old answer is one kind of wrong answer. To see whether RLVR makes only the old answer more common, we compare it with three other kinds of wrong answers, which we call \emph{controls}:
\begin{itemize}
\item the \emph{most common wrong answer}: the wrong answer other than the old answer that the base model gives most often. We choose it using 8 of the base model's 16 responses and count it, in both models, in the other 8. An answer chosen as the most common in the same responses in which it is counted would look more common in the base model than it is, and its RLVR ratio would be too low;
\item \emph{equally common wrong answers}: wrong answers that the base model gives exactly as often as the old answer, compared with the old answer through a regression (Appendix~\ref{app:freqreg});
\item the \emph{sibling answer}. The modified versions were published in 2025, after all our base models were trained, so the sibling answer cannot have been seen in pretraining.
\end{itemize}
For each control, the \emph{excess} is the old answer's RLVR ratio divided by the control's RLVR ratio; for example, against the sibling answer it is 1.21/0.98, about 1.23. An excess above 1 means that RLVR makes the old answer more common than the control; an excess of 1 means that RLVR changes both equally.

\paragraph{Statistics.} Intervals are 95\% bootstrap intervals: we resample the original problems, with each original problem and its two modified versions kept together. To combine the six pairs, we average their RLVR ratios and excesses on a log scale, and in each bootstrap draw all pairs use the same resampled problems; random-effects meta-analysis, which treats the pairs as a sample of all pairs, is reported in Appendix~\ref{app:details}. Our main results are the three pooled excesses of Section~\ref{sec:public}, one for each control; because there are three, we also report Bonferroni-corrected intervals. To check that our methods do not create an effect where there is none, we split each base model's own responses into two halves and treat one half as a pretend base model and the other as a pretend RLVR model, so that every RLVR ratio and excess should be 1. Averaged over 50 such splits, every RLVR ratio and excess we report as a main result lies between 0.89 and 1.12 (a variant with problem fixed effects reaches 1.17; Appendix~\ref{app:details}).

\paragraph{Contamination.} To see how well each base model knows the original problems, we give it the first 60\% of each original problem and count the problem as reproduced if the model continues it word for word \citep{wu2025reasoning}. On 325 competition problems published in 2026, after all our models (AIME, HMMT and ArXivMath sets from MathArena \citep{balunovic2025matharena}), every 7--8B base model reproduces at most 0.3\%, so the test rarely counts a problem as reproduced when the model cannot have seen it. Table~\ref{tab:public} lists the share of the original problems that each base model reproduces; Section~\ref{sec:fresh} also scores how familiar each original problem is with Min-K\%.

\section{RLVR makes the old answer more common, but not other wrong answers}
\label{sec:public}

\begin{figure}[t]
\centering
\includegraphics[width=\linewidth]{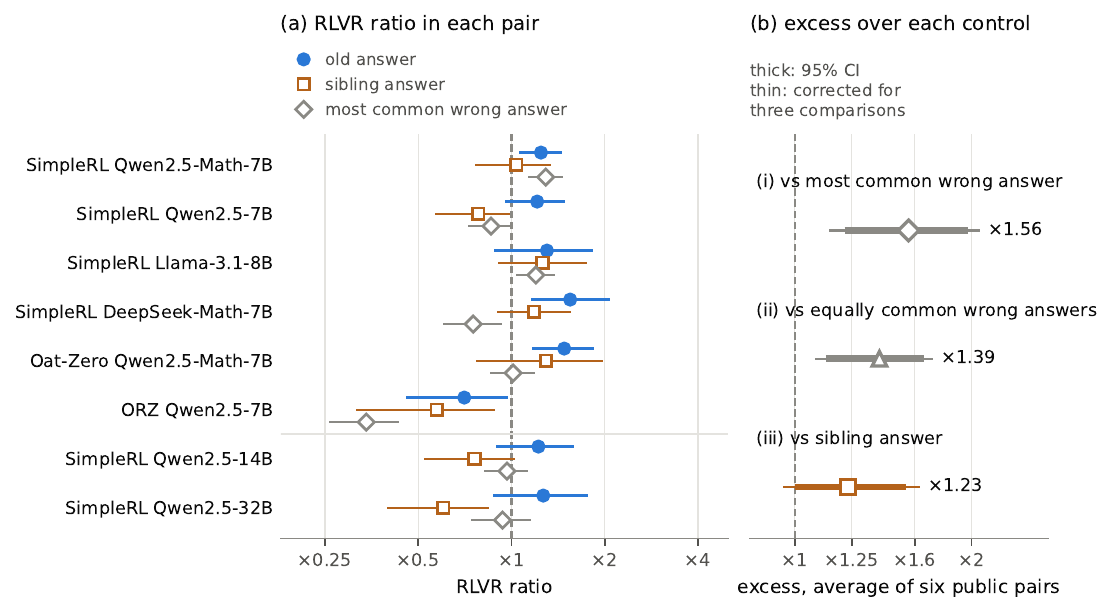}
\caption{RLVR ratios of the old answer and two controls in each public pair (a), and the old answer's excess over each of the three controls, averaged over the six public pairs (b). (a) Each point is an answer's RLVR ratio: the number of times the RLVR model gives the answer divided by the number of times the base model gives it; the most common wrong answer is counted in responses 9--16. Top: the six public pairs; bottom: the two larger SimpleRL-Zoo pairs, not included in the averages. (b) The excess is the old answer's RLVR ratio divided by the control's RLVR ratio, each counted in the same responses (Table~\ref{tab:main}). Thick bars: 95\% intervals; thin bars: intervals widened for three comparisons (98.3\%).}
\label{fig:selective}
\end{figure}

This section compares, in the six public pairs, the old answer with the three controls of Section~\ref{sec:setup}: (i) the most common wrong answer, (ii) equally common wrong answers and (iii) the sibling answer. Averaged over the six public pairs, the old answer's RLVR ratio is above 1 in every comparison, and the RLVR ratio of every control is at or below 1 (Table~\ref{tab:main}).

\paragraph{The old answer's RLVR ratio is above 1.} The old answer's RLVR ratio is above 1 in five of the six public pairs and below 1 in one, ORZ ($0.70$). Averaged over the six public pairs, the old answer's RLVR ratio is $1.21$ (95\% CI 1.07--1.35). This interval treats the six public pairs as the only pairs of interest. If the six public pairs are instead treated as a sample from all pairs of a base model and an RLVR model, the interval is 0.96--1.61 and includes 1 (Appendix~\ref{app:details}). So RLVR makes the old answer more common in the six public pairs, but the six public pairs are not enough to show that RLVR does so in general.

\paragraph{Main result (Figure~\ref{fig:selective}, Table~\ref{tab:public}).} Table~\ref{tab:main} compares the old answer with each of the three controls, averaged over the six public pairs. In each comparison, the old answer and the control are counted in the same responses. The sibling answer is known before any response is read, so the old answer and the sibling answer are both counted in all 16 responses to every modified version. The most common wrong answer is chosen from the base model's responses 1--8 (Section~\ref{sec:setup}), so the old answer and the most common wrong answer are both counted only in responses 9--16, and only on the modified versions for which a most common wrong answer could be chosen. Equally common wrong answers are also counted in responses 9--16, through the regression of Appendix~\ref{app:freqreg}. Because each comparison counts different responses, the old answer's RLVR ratio differs between the three rows of Table~\ref{tab:main}.

\begin{table}[t]
\caption{The old answer compared with each control, averaged over the six public pairs. In each row, the old answer and the control are counted in the same responses. Excess: the old answer's RLVR ratio divided by the control's RLVR ratio. Brackets: 95\% intervals.}
\label{tab:main}
\centering
\small
\resizebox{\linewidth}{!}{\begin{tabular}{llrrr}
\toprule
Control & Responses counted & Old answer's RLVR ratio & Control's RLVR ratio & Excess \\
\midrule
(i) Most common wrong answer & 9--16, modified versions with a most common wrong answer & 1.31 [1.04, 1.60] & 0.84 [0.77, 0.91] & 1.56 [1.22, 1.97] \\
(ii) Equally common wrong answers & 9--16, regression (Appendix~\ref{app:freqreg}) & 1.24 [1.04, 1.43] & 0.89 [0.76, 1.03] & 1.39 [1.14, 1.65] \\
(iii) Sibling answer & 1--16, all modified versions & 1.21 [1.07, 1.35] & 0.98 [0.80, 1.15] & 1.23 [1.00, 1.55] \\
\bottomrule
\end{tabular}}
\end{table}

In single pairs, the excess is above 1 in all six public pairs against equally common wrong answers and against the sibling answer. Against the most common wrong answer it is above 1 in five; the exception is Llama-3.1-8B, whose base model solves only 4\% of the problems. For most single pairs the 95\% interval of the excess includes 1, so the evidence rests on the averages over the six public pairs. Because we make three comparisons, we also widen each interval to 98.3\% (Bonferroni). The excess against the most common wrong answer (1.15--2.06) and the excess against equally common wrong answers (1.09--1.71) still exclude 1; the excess against the sibling answer (0.96--1.62) does not.

\paragraph{Two base models rarely put their final answer in a box.} The base models of DeepSeek-Math-7B and ORZ rarely write their final answer in a box, while their RLVR models usually do, so the rule that reads the final answer may read the two models differently. We therefore read every response again with two other rules (Appendix~\ref{app:extract}). The excess against (iii) the sibling answer stays at $1.27$--$1.40$, because the sibling answer is fixed in advance. The excesses against (i) the most common wrong answer and (ii) equally common wrong answers change more, because these two controls are not fixed in advance: they depend on which answers the rule reads from the base model's responses. For example, the rule that takes the last number in a response reads ``the answer is 3/4'' as 4. Under this last-number rule, the excess against the most common wrong answer is $1.17$ (95\% CI 0.94--1.43), so under this rule we cannot conclude that RLVR makes the old answer more common than the most common wrong answer.

\begin{table}[t]
\caption{RLVR ratios and excesses in each public pair, on both modified versions. Reproduced: share of the 170 tested original problems that the base model continues word for word (Section~\ref{sec:setup}). Accuracy: share of responses to the modified versions that are correct, base model $\to$ RLVR model. Old answer, sibling answer: RLVR ratios in all 16 responses. Most common wrong answer: RLVR ratio in responses 9--16. Excesses (i)--(iii): the old answer's RLVR ratio divided by the control's RLVR ratio, each counted in the same responses as in Table~\ref{tab:main}. Average: the six public pairs, not including the two larger pairs below. Brackets: 95\% intervals.}
\label{tab:public}
\centering
\small
\resizebox{\linewidth}{!}{\begin{tabular}{lrrrrrrrr}
\toprule
Recipe, base & Reproduced & Accuracy & Old answer & Sibling answer & Most common wrong answer (9--16) & Excess (i) most common & Excess (ii) equally common & Excess (iii) sibling \\
\midrule
SimpleRL, Qwen2.5-Math-7B & 72.4\% & 36.7$\to$52.2 & 1.24 [1.07, 1.44] & 1.04 & 1.29 & 1.21 [0.82, 1.84] & 1.21 [0.94, 1.53] & 1.19 [0.89, 1.67] \\
Oat-Zero, Qwen2.5-Math-7B & 72.4\% & 32.8$\to$55.8 & 1.48 [1.18, 1.82] & 1.29 & 1.01 & 1.71 [1.08, 2.47] & 1.56 [1.19, 2.03] & 1.16 [0.73, 2.02] \\
SimpleRL, Qwen2.5-7B & 59.4\% & 36.5$\to$51.3 & 1.21 [0.96, 1.48] & 0.78 & 0.86 & 1.63 [1.11, 2.32] & 1.52 [1.12, 2.11] & 1.54 [1.08, 2.29] \\
ORZ, Qwen2.5-7B & 59.4\% & 26.5$\to$58.2 & 0.70 [0.46, 0.97] & 0.57 & 0.34 & 2.11 [0.88, 3.93] & 1.67 [0.89, 2.65] & 1.21 [0.68, 2.30] \\
SimpleRL, Llama-3.1-8B & 3.5\% & 3.9$\to$7.3 & 1.30 [0.89, 1.82] & 1.26 & 1.20 & 0.95 [0.52, 1.55] & 1.05 [0.55, 1.93] & 1.05 [0.61, 1.70] \\
SimpleRL, DeepSeek-Math-7B & 0.0\% & 6.3$\to$13.9 & 1.55 [1.16, 2.06] & 1.18 & 0.75 & 2.15 [1.16, 3.89] & 1.45 [0.82, 2.50] & 1.30 [0.83, 2.01] \\
\midrule
Average, six public pairs & & & 1.21 [1.07, 1.35] & & & 1.56 [1.22, 1.97] & 1.39 [1.14, 1.65] & 1.23 [1.00, 1.55] \\
\midrule
SimpleRL, Qwen2.5-14B & 63.5\% & 36.6$\to$56.9 & 1.22 [0.90, 1.58] & 0.76 & 0.97 & 1.36 [0.83, 2.03] & 1.36 [0.90, 1.90] & 1.59 [1.06, 2.45] \\
SimpleRL, Qwen2.5-32B$^\dagger$ & 68.8\% & 34.4$\to$62.6 & 1.27 [0.88, 1.75] & 0.60 & 0.94 & 1.85 [1.04, 3.05] & 1.53 [0.90, 2.55] & 2.09 [1.30, 3.55] \\
\bottomrule
\end{tabular}}
\\[2pt]{\footnotesize $^\dagger$FP8 weights and KV cache for both checkpoints. The SimpleRL-Zoo Mistral-Small-24B pair is omitted: 69\% of its RL responses exceed 8{,}192 tokens without an answer.}
\end{table}

\section{Our own RLVR training also makes the old answer more common}
\label{sec:causal}

The six public pairs differ in more than RLVR: they start from different base models and use different training problems and settings. To change one thing at a time, we run RLVR ourselves on Qwen2.5-1.5B, a smaller base model that is not among the six public pairs, with SimpleRL-Zoo, the recipe of four of the six public pairs. We ask three questions. First, does the RLVR model we train also make the old answer more common? Second, does RLVR need to train on problems that closely match the original problems? Third, does RLVR still make the old answer more common when the reward is given at random? The answers are yes, no and no.

\paragraph{Training.} We run the SimpleRL-Zoo training code on Qwen2.5-1.5B with the recipe that the SimpleRL-Zoo authors set for this model \citep{simplerlcode}. The training problems are the 8{,}523 problems of MATH levels 3--5, which include 256 of the 278 original problems of MATH-Perturb but none of the modified versions. Our training reproduces the published results: accuracy on MATH-500 rises from 29--31\% before training to 57--62\% by training step 80--100, against 29.6\% and 59.0\% published by the SimpleRL-Zoo authors. Every 10 training steps, we take the model saved at that step (a checkpoint) and let it answer each modified version 16 times, exactly as for the public pairs. Unless stated otherwise, we report RLVR ratios averaged over all checkpoints from training step 40 on. We train under four conditions:
\begin{itemize}
\item \textbf{R0}: the recipe unchanged, run twice with different random seeds;
\item \textbf{R1}: the recipe without the 257 training problems whose text is at least 90\% identical to an original problem or a modified version of MATH-Perturb, run twice; reworded copies may remain (Appendix~\ref{app:details});
\item \textbf{R2}: the reward is given at random, regardless of whether the answer is correct, run once for 60 training steps;
\item \textbf{R3}: a 100 times stronger penalty for moving away from the base model (the KL penalty), run once.
\end{itemize}

\begin{figure}[t]
\centering
\includegraphics[width=0.60\linewidth]{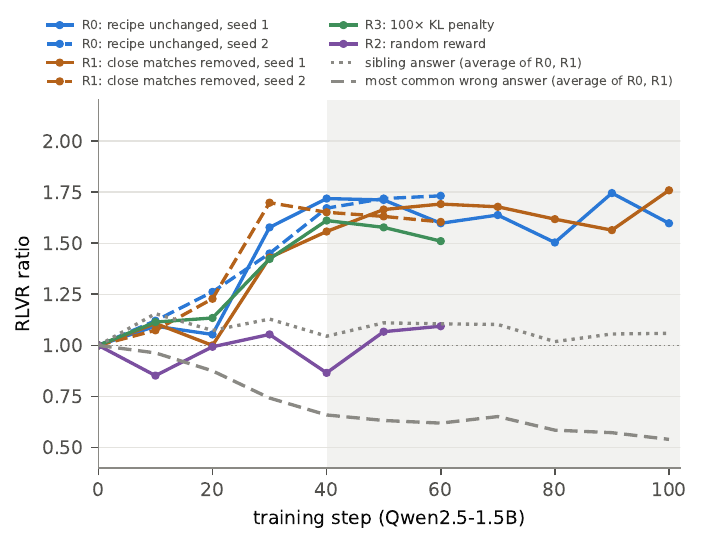}
\caption{RLVR ratios during our RLVR training of Qwen2.5-1.5B. Coloured lines: the old answer's RLVR ratio in each run. Grey lines: the RLVR ratios of the sibling answer and of the most common wrong answer, averaged over the four R0 and R1 runs; the most common wrong answer is counted in responses 9--16. Shaded: the checkpoints from training step 40 on, over which we average.}
\label{fig:causal}
\end{figure}

\paragraph{First question: our RLVR model also makes the old answer more common.} In both R0 runs (recipe unchanged), the old answer's RLVR ratio rises from about 1.1 at training step 10 to 1.5--1.7 by step 40 and stays there (Figure~\ref{fig:causal}). Averaged over the checkpoints from step 40 on, the old answer's RLVR ratio is 1.66, the RLVR ratio of the most common wrong answer is 0.61, and the RLVR ratio of the sibling answer is 1.08. The comparison with equally common wrong answers is in Appendix~\ref{app:details}.

\paragraph{Second question: RLVR does not need to train on close matches of the original problems.} In R1 (close matches removed), we remove the 257 training problems that closely match an original problem or a modified version. Averaged over the checkpoints from step 40 on, the old answer's RLVR ratio is 1.64, the RLVR ratio of the most common wrong answer is 0.62, and the RLVR ratio of the sibling answer is 1.07, nearly the same as in R0 (recipe unchanged; 1.66, 0.61 and 1.08). R1 removes the original problems only from the RLVR training problems, and reworded copies may remain. The base model may also have seen the original problems in pretraining: Qwen2.5-1.5B reproduces 46.5\% of the original problems word for word.

\paragraph{Third question: with a random reward, the old answer does not become more common.} In R2 (random reward), the reward is given at random, so the model is not rewarded for correct answers. Averaged over the checkpoints from step 40 on, the old answer's RLVR ratio is 1.00, the RLVR ratio of the most common wrong answer is 0.92, and the RLVR ratio of the sibling answer is 1.08. So the training problems, the template and the training code alone do not make the old answer more common. R2 has two limits. First, under R2 the model learns almost nothing: its accuracy on the modified versions goes from 8.7\% to 9.7\%. R2 therefore cannot tell whether the old answer needs a reward for correct answers, or only training that changes the model in any way. Second, R2 is a single run of 60 training steps, while a random reward has been reported to improve Qwen2.5-Math gradually over 300 training steps \citep{shao2025spurious}. So R2 does not show that a random reward can never make the old answer more common (Appendix~\ref{app:details}).

\paragraph{An additional check: a 100 times stronger KL penalty does not prevent the old answer from becoming more common.} RLVR training usually includes a KL penalty that keeps the RLVR model close to its base model. In R3 (100 times stronger KL penalty), training still changes the model about as much as in R0: at training step 60, its accuracy on the modified versions is 26.6\%, against 28.2--28.8\% in R0. Averaged over the checkpoints from step 40 on, the old answer's RLVR ratio is 1.57, the RLVR ratio of the most common wrong answer is 0.69, and the RLVR ratio of the sibling answer is 1.11. Because accuracy rises almost as much as in R0, this KL penalty is still too weak to hold the model close to its base model; a much stronger KL penalty might prevent the old answer from becoming more common, but would also prevent most of the gain in accuracy.

\section{On newly written problems, RLVR does not make the old answer more common}
\label{sec:fresh}

The original problems of MATH-Perturb are well known, and the base models have probably seen them in pretraining. To test whether the results of Sections~\ref{sec:public} and~\ref{sec:causal} also hold when no model can have seen the original problems, we wrote 260 new problems, each with one modified version, and gave them, without further training, to the six public pairs and to our own pair (R0). We ask three questions. First, does RLVR make the old answer more common on the 260 newly written problems? No: averaged over the seven pairs, the old answer's RLVR ratio is 0.68 on the 260 newly written problems, against 1.17 on the simple versions of MATH-Perturb. Second, on the 260 newly written problems, does the old answer at least fall less than the most common wrong answer? Possibly, but the evidence is weak. Third, is the difference between MATH-Perturb and the 260 newly written problems caused by the base models having seen the original problems of MATH-Perturb in pretraining? We cannot tell: the two sets of problems also differ in source, style and difficulty, and our tests of familiarity do not settle the question.

\paragraph{The 260 newly written problems.} In 2026, after all the models we test were released, we wrote 260 problems in the style of MATH levels 3--5. Each problem has one modified version that changes a number or a condition, like the simple versions of MATH-Perturb. The answers were computed by programs and checked by an independent solution; the two agree on all 260. 23 of the 260 problems closely resemble an existing MATH problem; leaving them out changes no result in this section by more than 0.04 (Appendix~\ref{app:details}). Because each problem has only one modified version, there is no sibling answer, so we use only the other two controls.

\begin{table}[t]
\caption{The old answer on the 260 newly written problems and on the simple versions of MATH-Perturb, for the same pairs. Accuracy: share of the 260 newly written original problems answered correctly, base model $\to$ RLVR model. Old answer: RLVR ratio in all 16 responses; new / simple: the RLVR ratio on the 260 newly written problems divided by that on the simple versions. Excess (i): the old answer's excess over the most common wrong answer, both counted in responses 9--16 (as in Table~\ref{tab:main}). Our own pair is R0, seed 1, at training step 100. $^*$Same base model and recipe as R0; not included in the average. Average: the seven pairs. Brackets: 95\% intervals.}
\label{tab:fresh}
\centering
\small
\resizebox{\linewidth}{!}{\begin{tabular}{lrrrrrr}
\toprule
 & & \multicolumn{3}{c}{Old answer's RLVR ratio} & \multicolumn{2}{c}{Excess (i) over most common} \\
\cmidrule(lr){3-5}\cmidrule(lr){6-7}
Pair & Accuracy, new & Simple & New & New / simple & Simple & New \\
\midrule
Qwen2.5-1.5B, retrained R0 & 25.7$\to$69.8 & 1.29 [0.75, 2.04] & 1.03 [0.47, 1.94] & 0.80 [0.32, 1.85] & 1.85 [0.94, 3.56] & 9.55 [3.85, 30.21] \\
\quad retrained R1 (close matches removed)$^*$ & 25.7$\to$69.7 & 1.44 [0.88, 2.21] & 0.80 [0.30, 1.57] & 0.55 [0.19, 1.29] & 2.44 [1.25, 4.66] & 3.97 [1.16, 10.56] \\
\quad released SimpleRL checkpoint$^*$ & 25.7$\to$68.6 & 1.36 [0.81, 2.17] & 1.00 [0.40, 1.95] & 0.74 [0.26, 1.68] & 2.08 [1.09, 3.84] & 4.16 [1.35, 12.26] \\
SimpleRL, Qwen2.5-7B & 68.5$\to$83.7 & 1.07 [0.70, 1.49] & 0.59 [0.09, 0.90] & 0.55 [0.08, 1.00] & 1.41 [0.85, 2.20] & 1.53 [0.36, 2.95] \\
ORZ, Qwen2.5-7B & 57.0$\to$89.6 & 0.45 [0.19, 0.84] & 0.24 [0.06, 0.48] & 0.52 [0.12, 1.57] & 1.66 [0.58, 3.88] & 1.82 [0.24, 7.14] \\
SimpleRL, Qwen2.5-Math-7B & 64.3$\to$84.4 & 1.21 [0.89, 1.57] & 0.87 [0.55, 1.23] & 0.72 [0.42, 1.14] & 1.15 [0.74, 1.68] & 0.78 [0.35, 1.35] \\
Oat-Zero, Qwen2.5-Math-7B & 49.4$\to$87.2 & 1.51 [1.11, 1.98] & 1.13 [0.32, 1.93] & 0.74 [0.21, 1.39] & 1.48 [0.93, 2.27] & 1.30 [0.37, 3.46] \\
SimpleRL, DeepSeek-Math-7B & 18.8$\to$33.8 & 1.53 [1.06, 2.16] & 0.60 [0.36, 0.94] & 0.39 [0.21, 0.71] & 2.36 [1.35, 4.36] & 0.90 [0.40, 1.83] \\
SimpleRL, Llama-3.1-8B & 7.4$\to$17.8 & 1.76 [1.10, 2.59] & 0.75 [0.40, 1.18] & 0.43 [0.20, 0.82] & 1.42 [0.79, 2.42] & 0.62 [0.23, 1.15] \\
\midrule
Average, seven pairs & & 1.17 [0.94, 1.38] & 0.68 [0.39, 0.88] & 0.58 [0.32, 0.82] & 1.58 [1.20, 1.99] & 1.47 [0.83, 2.25] \\
\bottomrule
\end{tabular}}
\end{table}

\paragraph{First question: on the 260 newly written problems, the old answer does not become more common.} Averaged over the seven pairs, the old answer's RLVR ratio is 0.68 (95\% CI 0.39--0.88) on the 260 newly written problems and 1.17 (0.94--1.38) on the simple versions of MATH-Perturb (Table~\ref{tab:fresh}). The old answer's RLVR ratio on the 260 newly written problems is therefore 0.58 times that on the simple versions (0.32--0.82). The two sets of problems differ in how often the base models solve them; when we match the two sets in how often each base model solves them, the old answer's RLVR ratio on the 260 newly written problems is 0.56 times that on the simple versions (0.32--0.83; Appendix~\ref{app:details}).

\paragraph{Second question: on the 260 newly written problems, the old answer may fall less than the most common wrong answer, but the evidence is weak.} Counted in responses 9--16, as in Table~\ref{tab:main}, the old answer's RLVR ratio on the 260 newly written problems is 0.60 and the RLVR ratio of the most common wrong answer is 0.41. The old answer's excess over the most common wrong answer is 1.47 (95\% CI 0.83--2.25), against 1.58 (1.20--1.99) on the simple versions of MATH-Perturb. The evidence is weak for three reasons. First, the interval of 1.47 includes 1. Second, most of the excess comes from our own pair (R0), in which RLVR removes the most common wrong answer almost entirely; over the six public pairs alone, the excess is 1.08 (0.57--1.63). Third, in our own pair, where the excess is largest, the comparison with equally common wrong answers gives 2.85 with an interval of 0.26--10.39, because on the 260 newly written problems few wrong answers are as common as the old answer. We decided on these comparisons after seeing the data (Appendix~\ref{app:details}).

\paragraph{Third question: familiarity with the original problems does not explain the difference for all base models.} To measure how familiar a base model is with an original problem, we use Min-K\% \citep{shi2023detecting}, which measures how well the base model predicts the least predictable words of a text; a text the base model has seen scores higher. The Qwen2.5 base models find the original problems of MATH-Perturb much more familiar than the 260 newly written problems, but Llama-3.1-8B and DeepSeek-Math-7B find both about equally familiar (Table~\ref{tab:familiarity}). Yet the old answer's RLVR ratio drops most from the simple versions to the 260 newly written problems in exactly these two pairs: the RLVR ratio on the 260 newly written problems is 0.43 times that on the simple versions for Llama-3.1-8B and 0.39 times for DeepSeek-Math-7B (Table~\ref{tab:fresh}). Within MATH-Perturb, the old answer's RLVR ratio on the most familiar third of the original problems is 0.97 times that on the least familiar third (0.69--1.44). Familiarity therefore fits the results of the Qwen2.5 base models, but not those of Llama-3.1-8B and DeepSeek-Math-7B.

\paragraph{A direct test of familiarity is inconclusive.} To change only whether the base model has seen a problem, we split the 260 newly written problems at random into two halves and continued pretraining Qwen2.5-1.5B on the original problems of one half, each with its solution or answer, so that the two halves differ only in whether the model has seen them. We then ran RLVR with the R0 recipe and asked the model the modified versions of both halves. If having seen the original problem made the old answer more common, its RLVR ratio would be higher on the seen half. After correcting for the difference between the same two halves in R0, the old answer's RLVR ratio on the seen half is 0.86 times that on the unseen half, with an interval (95\% CI 0.21--4.32) too wide to tell either way. The extra pretraining also changed the model in other ways: by training step 60, RLVR raised its accuracy on the modified versions by only about half as much as in R0, so the old answer may not yet have had time to become more common (Appendix~\ref{app:c2}).

\section{The RLVR model reads the modified version but still ends on the old answer}
\label{sec:mechanism}

Why does RLVR make the old answer more common on MATH-Perturb? One possibility is that the RLVR model recognises the original problem and gives its answer without reading the modified version. We test this possibility in three ways on the four SimpleRL-Zoo 7--8B pairs (Appendix~\ref{app:mechanism}), and find no sign of it:
\begin{itemize}
\item \textbf{The model reads the modified version.} In 94--96\% of the responses that give the old answer, the model uses words that occur only in the modified version, about as often as in correct responses (95--97\%).
\item \textbf{Before reasoning, RLVR does not favour the old answer.} We give the model a modified version followed directly by ``The final answer is'', so that it must answer without reasoning. RLVR makes the model more likely to write both the old answer and the correct answer, and the correct answer at least as much as the old answer.
\item \textbf{Early in reasoning, RLVR does not favour the old answer.} We stop each response after the first quarter of its reasoning and again ask for the final answer, as in \citet{lanham2023faithfulness}. Before and after RLVR, about the same share of responses, 41--47\%, favour the old answer at this point, except for Qwen2.5-7B.
\end{itemize}
So RLVR does not make the model lean toward the old answer from the start; it changes how often the model's reasoning ends on the old answer, as in the 738 example. These tests describe the responses but do not show why the reasoning ends on the old answer. They also do not test another explanation: that RLVR makes more common the answers that the base model already finds likely \citep{shao2025spurious,wu2025reasoning}.

\section{Related work}

\paragraph{What RLVR changes.} When many responses are sampled for each problem, RLVR models rarely solve problems that their base models cannot solve \citep{yue2025does}. RLVR has also been argued to keep, rather than widen, the set of answers that the base model can give \citep{wu2025invisible}. RL training after pretraining strengthens behaviours learned in pretraining \citep{zhao2025echo} and makes responses less varied \citep{cui2025entropy}; RLHF also makes responses less varied than supervised fine-tuning does \citep{kirk2023rlhf}. We ask which wrong answers RLVR makes more common. If RLVR changed each answer only according to how often the base model gives it, the old answer and equally common wrong answers would change equally. On MATH-Perturb, the old answer's RLVR ratio is 1.24, and the RLVR ratio of equally common wrong answers is 0.89 (Section~\ref{sec:public}). For Qwen2.5-Math, the template lowers the base model's accuracy and RLVR restores much of it, so gains measured against a base model prompted with the template overstate what RLVR adds \citep{liu2025understanding}. When the base model of Qwen2.5-Math-7B is prompted with the bare question instead, the old answer's RLVR ratio falls from 1.21 to 1.13 (1.00--1.26), but the old answer's three excesses barely change (Appendix~\ref{app:template}).

\paragraph{RLVR and contamination.} A reward given at random, or for something other than a correct answer, can also improve Qwen2.5-Math on MATH-500 \citep{shao2025spurious}. Later work traced this improvement to the base model having seen MATH-500 problems in pretraining and memorized their answers \citep{wu2025reasoning,spuriousparadox2026}. These studies ask why such rewards improve accuracy; we ask which wrong answers RLVR makes more common. In our own training of Qwen2.5-1.5B, a reward given at random barely changes accuracy and does not make the old answer more common, but this run is short (60 training steps; Section~\ref{sec:causal}). To see how well each base model knows the original problems, we use the test of \citet{wu2025reasoning}: the base model is given the start of a problem, and we check whether it continues the problem word for word (Section~\ref{sec:setup}). This test is the simplest of several contamination tests \citep{golchin2023time,shi2023detecting,oren2023proving,dong2024generalization}, and we use it only to compare the base models with each other. Min-K\% \citep{shi2023detecting,zhang2024minkpp}, which we use to score how familiar each original problem is (Section~\ref{sec:fresh}), is high when the base model has seen the text or many similar texts; a high score does not show that the base model has memorized that specific problem \citep[cf.][]{zhang2023counterfactual}.

\paragraph{Familiarity and frequency.} The accuracy of a language model rises with how often the terms of a problem occur in its pretraining data \citep{razeghi2022impact} and with how probable the correct output is \citep{mccoy2023embers}. Familiarity with the original problems could therefore explain why RLVR makes the old answer more common on MATH-Perturb but not on the 260 newly written problems. Our tests of this explanation do not settle it (Section~\ref{sec:fresh}). Within MATH-Perturb, the old answer's RLVR ratio on the most familiar third of the original problems is 0.97 times that on the least familiar third, so the old answer does not become more common on the original problems that the base model finds more familiar; familiarity also does not fit the results of Llama-3.1-8B and DeepSeek-Math-7B. When we make half of the 260 newly written problems familiar to the base model by further pretraining, the result is too uncertain to tell whether the old answer becomes more common.

\paragraph{Modified problems.} Language models make more errors when well-known problems or tasks are changed \citep{wu2023reasoning,srivastava2024functional,mirzadeh2024gsm,li2024gsmplus,gulati2025putnam,zhang2024gsm1k}, and often repeat the solution of the original problem \citep{yan2025recitation,huang2025mathperturb}. The authors of MATH-Perturb also count how many of the wrong answers are the old answer, find fewer than 10\% for most models, and conclude that giving the old answer is not the main kind of error \citep{huang2025mathperturb}. This does not conflict with our results: the old answer can be a small share of the wrong answers and still become more common after RLVR.

\section{Limitations and conclusion}
\label{sec:conclusion}

\paragraph{Limitations.}
\begin{itemize}
\item \textbf{Few recipes.} The six public pairs come from three recipes, four of them from SimpleRL-Zoo, and several share a base model. The averages over the six public pairs therefore do not show that RLVR makes the old answer more common in general: when the six public pairs are treated as a sample from all pairs, the interval of the old answer's RLVR ratio is 0.96--1.61 and includes 1. In most single pairs, the 95\% interval of the excess includes 1.
\item \textbf{One model for our own training.} We run RLVR ourselves only on Qwen2.5-1.5B, with one recipe, and run each condition once or twice. Qwen2.5-1.5B reproduces 46.5\% of the original problems word for word, so it has probably seen many of them in pretraining. The run with a random reward lasts 60 training steps, and in it the model learns almost nothing: its accuracy on the modified versions goes from 8.7\% to 9.7\%. This run therefore cannot tell whether the old answer needs a reward for correct answers, or only training that changes the model.
\item \textbf{The 260 newly written problems differ from MATH-Perturb in more than familiarity.} The 260 newly written problems differ from MATH problems in source and style, and, for the Qwen2.5 base models, also in difficulty. Matching the two sets of problems in how often each base model solves them does not change the results, but it does not capture every aspect of difficulty. The answers of the 260 newly written problems were computed by programs and checked by an independent solution, not by a person. The finding that familiarity does not fit the results of Llama-3.1-8B and DeepSeek-Math-7B rests on two pairs, and we grouped the base models in this way after seeing the results.
\item \textbf{RLVR may remove the controls for a different reason.} The old answer comes from solving the modified version as if it were the original problem, so a model that does this gives the same wrong answer every time. Many other wrong answers come from mistakes such as a wrong calculation, which differ from response to response. If RLVR removes such mistakes faster than it removes the habit of solving the original problem, the controls become less common faster than the old answer, and the excesses are above 1 even if nothing about the original problem matters. Two results argue against this, but neither rules it out. On the 260 newly written problems, the old answer also comes from solving the original problem, yet its RLVR ratio is 0.68. When we compare the old answer only with wrong answers that the base model gives in at least 4 of its responses 1--8, the excess is still 1.33 (1.06--1.60); but this comparison rests on 40 old answers, 30 of them from the two Qwen2.5-Math-7B pairs, and we added it after seeing the main results (Appendix~\ref{app:freqreg}).
\item \textbf{The direct test of familiarity is weak.} In this test, we continue pretraining Qwen2.5-1.5B on the original problems of a random half of the 260 newly written problems, shortly before RLVR (Section~\ref{sec:fresh}). This differs from pretraining, in which a model may see a well-known problem many times and long before RLVR. The extra pretraining also slows RLVR: by training step 60, RLVR raises accuracy on the modified versions by only about half as much as in R0, so the old answer may not yet have had time to become more common. The result, 0.86 (0.21--4.32), is too uncertain to tell either way. The test therefore rules out neither familiarity from pretraining nor other properties of well-known problems.
\item \textbf{How the final answer is read.} The base models of DeepSeek-Math-7B and ORZ rarely put their final answer in a box, while their RLVR models usually do. When we read every response again with two other rules, the old answer's RLVR ratio is 1.18 and 1.29, and the excess against the sibling answer is 1.40 and 1.27 (Appendix~\ref{app:extract}). The excess against the most common wrong answer, however, ranges from 1.17 to 1.97. Under the rule that takes the last number in a response, the interval of this excess includes 1. Under the same rule, the excess against equally common wrong answers is 1.20, and its interval includes 1 once we correct for making three comparisons.
\item \textbf{Other.} In the check of Section~\ref{sec:setup}, where half of a base model's responses play the base model and the other half play the RLVR model, the 95\% intervals of some single pairs include 1 in as few as 44 of 50 splits; the intervals of single pairs may therefore be too narrow (Appendix~\ref{app:details}). On 500 problems of GSM-Symbolic \citep{mirzadeh2024gsm}, modified versions of grade-school problems, RLVR makes the old answer less common in all four SimpleRL-Zoo pairs, and it also makes a randomly chosen wrong answer less common (Appendix~\ref{app:details}). We run the Qwen2.5-32B pair with lower numerical precision (FP8).
\end{itemize}

\paragraph{Conclusion.} On MATH-Perturb, RLVR makes the old answer, the answer of the original problem before it was modified, more common: averaged over six public pairs, the old answer's RLVR ratio is 1.21, while the most common wrong answer becomes less common and the sibling answer stays about as common. Our own RLVR training of Qwen2.5-1.5B also makes the old answer more common, also when the training problems that closely match the original problems are removed. On the 260 newly written problems, the old answer's RLVR ratio is 0.68. The RLVR model that gives the old answer usually reads the modified version, so it does not simply recall the answer of the original problem. Why RLVR makes the old answer more common on MATH-Perturb remains open: the base models may have seen the original problems, but the 260 newly written problems also differ from MATH in source and style, and our direct test of familiarity is inconclusive. The lesson for evaluating RLVR is that a test built from modified versions of well-known problems can show effects of RLVR that do not appear on newly written problems. Tests of RLVR on modified problems should therefore count how often the old answer appears before and after RLVR, compare the old answer's RLVR ratio with the RLVR ratios of other wrong answers, and include newly written problems.

\section*{CRediT authorship contribution statement}
\textbf{Mao Li:} Conceptualization, Methodology, Software, Validation, Formal analysis, Investigation, Data curation, Writing -- original draft, Writing -- review and editing, Visualization, Project administration.

\section*{Declaration of competing interest}
The author has no known competing financial interests or personal relationships that could have appeared to influence the work reported in this paper.

\section*{Funding}
This research did not receive any specific grant from funding agencies in the public, commercial, or not-for-profit sectors.

\section*{Data availability}
The 260 newly written problems, their modified versions, the programs that compute their answers and the code behind every reported number are available at \url{https://github.com/maoli67660/rlvr-old-answers} (release v1.0). The data are released under CC BY 4.0 and the code under the MIT licence. The dataset documentation is in the supplementary material (\texttt{DATASHEET.pdf}).

\section*{Acknowledgements}
The author thanks Wei Zheng for comments on and edits to the title, abstract and introduction.

\section*{Declaration of generative AI and AI-assisted technologies in the manuscript preparation process}
During the preparation of this work the author used Claude Opus 5.5 (Anthropic) to write the 260 newly written problems, their modified versions and the programs that compute their answers; a separate instance, without access to these answers, solved each problem to check them (Section~\ref{sec:fresh}). The author also used the same tool to label error types (Appendix~\ref{app:manual}), to help write the analysis code and to edit the text. After using this tool, the author reviewed and edited the content as needed, checked the code and every reported number, and takes full responsibility for the content of the published article.

\bibliographystyle{elsarticle-num-names}
\bibliography{refs}

\appendix
\renewcommand\thesection{\Alph{section}}

\section{Detailed results}
\label{app:details}

This appendix gives the full statistics behind Sections~\ref{sec:setup}--\ref{sec:mechanism}: per-pair ranges, random-effects meta-analyses, calibration and the variants that the main text summarises.

\subsection{Setup (Section~\ref{sec:setup})}

\paragraph{Matched base/RLVR pairs.} We use six public pairs in which an RLVR checkpoint was trained directly from a public base model, with no supervised fine-tuning in between. They cover three recipes and three model families. Four of the six come from one recipe, SimpleRL-Zoo \citep{zeng2025simplerl}, which applies GRPO \citep{shao2024deepseekmath} with the same hyperparameters to Qwen2.5-Math-7B, Qwen2.5-7B, Llama-3.1-8B and DeepSeek-Math-7B but chooses the training data per model (MATH level 3--5 for the Qwen bases, GSM8K and MATH level 1 for Llama-3.1-8B and DeepSeek-Math-7B) and uses a plain Question/Answer prompt for Llama-3.1-8B. Two come from independent recipes on the same Qwen bases: Oat-Zero-7B from Qwen2.5-Math-7B \citep{liu2025understanding} and Open-Reasoner-Zero-7B (ORZ) from Qwen2.5-7B \citep{hu2025orz}. For scale we add the SimpleRL-Zoo pairs at 14B and 32B (the 32B trained with a tenfold KL coefficient and evaluated with FP8 weights and KV cache); the 24B (Mistral-Small) pair could not be evaluated, since, even with an 8{,}192-token limit, 69\% of its RLVR model's responses run out of tokens without an answer. Each base model is prompted with its RLVR counterpart's training template (Appendix~\ref{app:template} repeats the analyses with Qwen2.5-Math-7B prompted with the bare question). We also audit OLMo-3-7B and Mistral-7B, which have no public RLVR pair, for contamination, and use Qwen2.5-1.5B for our own RLVR training (Section~\ref{sec:causal}).

\paragraph{Modified versions and their original problems.} MATH-Perturb rewrites 279 level-5 MATH problems \citep{hendrycks2021math} twice \citep{huang2025mathperturb}: a simple version (MATH-P-Simple) keeps the solution method, a hard version (MATH-P-Hard) changes it, and in both the answer changes. The release omits the original problems; we recover them by fuzzy matching against MATH within the same subject and MATH split (median similarity 98.7 out of 100; one unreliable match dropped), giving 278 original problems. Of the 558 modified versions, 556 have a recovered old answer and are scored; the eight hard versions reworded too heavily to be matched on their own inherit the original matched to the simple version of the same problem.

\paragraph{Sampling and grading.} We draw 16 samples per problem with vLLM at temperature 0.6, top-$p$ 0.95 and a 3{,}072-token limit. Answers are extracted with the protocol of SimpleRL-Zoo's evaluation code \citep{simplerlcode} (last boxed expression, else the text after ``the answer is'', else the last number) and compared with math-verify; Appendix~\ref{app:extract} repeats the analyses with a strict protocol that drops the last-number fallback, for the models whose base and RLVR models both box their answers. For the five modified versions with several valid answers, any one counts as correct.

\paragraph{RLVR ratio and controls.} The old answer's RLVR ratio counts the old answer among \emph{all} responses to the modified versions (Section~\ref{sec:setup}). The old answer's share of wrong answers only, which we report for comparison (Table~\ref{tab:cond}), rises whenever RLVR removes other wrong answers faster, so it is not our main measure. We count the three controls of Section~\ref{sec:setup} in exactly the same way as the old answer:
(i) the \emph{most common wrong answer}, the base model's most frequent wrong answer other than the old and new answers, chosen on base samples 1--8 (where it must occur at least twice) and counted in samples 9--16 of both models, so that it does not look more common in the base model than it is; the old answer is compared with it on the same samples;
(ii) \emph{equally common wrong answers}, all wrong answers that the base model gives as often as the old answer, because RLVR may remove frequent wrong answers faster than rare ones; they are compared with the old answer through a binomial regression on how often the base model gives each answer (a conditional Poisson model), in which the old answer's coefficient plays the role of the excess (Appendix~\ref{app:freqreg});
(iii) the \emph{sibling answer}, the answer of the other modified version of the same original problem, released in February 2025, after the base models of all our pairs, and dropped when it equals the old or the new answer.
The \emph{excess} against a control is the old answer's RLVR ratio divided by the control's RLVR ratio; we compute it as $\log(\text{ratio}_{\text{old}}) - \log(\text{ratio}_{\text{control}})$ and report $\exp(\cdot)$. An excess above 1 means that RLVR makes the old answer more common than the control, or less rare. A shuffled control, another problem's old answer, measures chance matches.

\paragraph{Inference and calibration.} Intervals for single pairs are 95\% percentile intervals from bootstrap resamples of original problems, so that a problem's two modified versions are drawn together, and pairs are pooled by random-effects meta-analysis with Hartung--Knapp--Sidik--Jonkman intervals \citep{inthout2014hksj}. Because pairs share problems and some share a base model, we also report the equal-weight mean of the pairs' log effects with one problem bootstrap shared by all pairs (joint bootstrap); our primary endpoints are the old-answer excesses against each of the three controls on MATH-Perturb under this joint bootstrap. Both pooled estimates describe these pairs on these problems. The joint bootstrap treats problems as random and the pairs as fixed. Since four of the six pairs share one recipe and pairs share base models, neither the meta-analytic intervals nor the prediction interval for a new pair extends to RLVR recipes unlike these three. To calibrate the estimators we split each base model's 16 samples at random into 6 selection samples and two scored sets of 5, which we treat as base and RLVR model. Over 50 splits of the base model of each of the six pairs (with its pair's template) and of Qwen2.5-1.5B, the mean null estimates across these seven are $0.96$--$1.03\times$ for the old-answer ratio, $0.94$--$1.06\times$ for the excess against the sibling answer and $0.93$--$1.12\times$ for the most-common excess, with 88--98\% of 95\% intervals covering 1 (94\% on average; the lowest, 44 of 50, for the old-answer ratio of Qwen2.5-Math-7B with the SimpleRL template). On the same splits the regression for equally common wrong answers averages $0.89$--$1.06\times$, with 84--98\% coverage. This null contains no sharpening, so it cannot show whether RLVR removes the base model's most common error faster than other errors for reasons unrelated to the old answer; the equally-common control addresses this, and Section~\ref{sec:fresh} returns to it.

\paragraph{Contamination audit.} Following the partial-prompt completion test of \citet{wu2025reasoning}, each base model receives the first 60\% of a problem's words and decodes greedily; we count a problem as reproduced when the continuation matches the remainder exactly after removing whitespace, scoring the 170 original problems whose remainder has at least ten words; results are in Section~\ref{sec:public}. On 325 problems published in 2026 (AIME, HMMT February and ArXivMath sets released by MathArena \citep{balunovic2025matharena}), scored the same way and published after every model we test (our counterpart of their clean benchmarks), every 7--8B base stays at or below 0.3\%, and Qwen2.5-1.5B reproduces none.

\subsection{Public pairs (Section~\ref{sec:public})}

\paragraph{Contamination by base.} Of the 170 tested original problems (Section~\ref{sec:setup}), Qwen2.5 bases reproduce 46--72\% verbatim (Qwen2.5-1.5B 46.5\%, Qwen2.5-7B 59.4\%, Qwen2.5-14B 63.5\%, Qwen2.5-32B 68.8\%, Qwen2.5-Math-7B 72.4\%), OLMo-3-7B 27.6\%, Llama-3.1-8B 3.5\%, Mistral-7B 0.6\% and DeepSeek-Math-7B none.

\paragraph{Excess against the sibling answer and the most common wrong answer (Figure~\ref{fig:selective}, Table~\ref{tab:public}).} The RLVR ratio of the sibling answer is $0.57$--$1.29\times$ and that of the most common wrong answer $0.34$--$1.29\times$, lower than the old answer's RLVR ratio in nearly every pair. Our primary estimate, the equal-weight mean of the six public pairs under one problem bootstrap shared by all pairs, puts the old-answer excess at $1.23\times$ (95\% CI 1.00--1.55) against the sibling answer and $1.56\times$ (1.22--1.97) against the most common wrong answer. Random-effects meta-analysis gives $1.25\times$ (Hartung--Knapp interval 1.09--1.44) with no detectable heterogeneity ($I^2=0$) and $1.51\times$ (1.12--2.04; $I^2=23\%$). All six pairs have a positive point estimate against the sibling answer and five against the most common wrong answer; Llama-3.1-8B, whose base model solves 4\% of the problems, shows essentially none. Individually, one pair is significant against the sibling answer and three against the most common wrong answer, so the evidence rests on the pooled estimates. The prediction intervals (Table~\ref{tab:public}) indicate that a new pair from recipes like these three would most likely show an excess against the sibling answer (0.98--1.61) but could show none against the most common wrong answer (0.93--2.46).

\paragraph{Regression for equally common wrong answers.} The most common wrong answer is, by construction, the base model's most frequent wrong answer, and GRPO penalises a wrong answer in proportion to how often it is sampled, so frequent errors may fall faster for reasons unrelated to the original problem. We therefore compare the old answer with all other wrong answers that the base model gives equally often. Every candidate answer to a modified version (the old answer, the sibling answer and each distinct wrong answer in base samples 1--8) is one observation, stratified by its count in samples 1--8 (0, 1, 2, 3 or 4+). Given its total count in samples 9--16 of the two models, its count in the RLVR model's samples is binomial, so a logistic regression on the strata and on indicators for the original and the sibling answer estimates the old answer's RLVR ratio relative to wrong answers of the same base frequency (Appendix~\ref{app:freqreg}). On the base-versus-base null this estimate averages $0.89$--$1.06\times$. Pooled over the six public pairs with one problem bootstrap shared by all pairs, the old-answer excess over equally common wrong answers is $1.39\times$ (1.14--1.65), and leaving out any one recipe gives $1.34$--$1.61\times$, every interval excluding 1 (Table~\ref{tab:freqreg}). Against the sibling answer at equal base frequency the excess is $1.26\times$ (0.98--1.70). With problem fixed effects, which compare answers only within a problem, the two estimates are $1.54\times$ and $1.81\times$, but this variant is noisier and less well calibrated (null means up to $1.17\times$). The base frequency of the most common wrong answer therefore does not account for the excess, although the comparison with the sibling answer becomes marginal once frequency is held fixed.

\paragraph{The old answer's RLVR ratio on its own is a weaker signal.} The old answer's RLVR ratio is above 1 in five of six pairs ($1.21$--$1.55\times$) and below 1 for ORZ ($0.70\times$), whose RLVR model removes other wrong answers even faster ($0.34\times$ for the most common wrong answer). Pooled by random-effects meta-analysis, the old answer's RLVR ratio is $1.24\times$ with an interval that includes 1 (0.96--1.61); under the joint bootstrap, which treats the six pairs as fixed, it is $1.21\times$ (1.07--1.35), so the rise is established for these pairs but not for the population of pairs they represent. Counting the old answer among wrong answers only gives a larger and misleading $1.65\times$ because RLVR removes 3.5--43\% of errors. The shuffled control is too rare to estimate precisely (0.3--0.8\% of errors).

\paragraph{Contamination and the old answer.} DeepSeek-Math-7B reproduces none of the original problems word for word, and its RLVR training problems (GSM8K and MATH level 1) contain one of them. Its excess against the most common wrong answer is nonetheless among the largest ($2.15\times$), but this excess depends strongly on how the final answer is read ($1.23$--$5.11\times$; Appendix~\ref{app:extract}), and the test of Section~\ref{sec:setup} only checks whether a base model continues a problem word for word. This pair therefore does not show that RLVR makes the old answer more common without contamination. The Qwen2.5 7B base models give the old answer in 3.6--6.3\% of their wrong answers, against 1.3--1.4\% for Llama-3.1-8B and DeepSeek-Math-7B; this comparison is confounded with accuracy, since Llama-3.1-8B and DeepSeek-Math-7B solve only 4--6\% of the problems.

\paragraph{The effect is concentrated on a subset of problems.} RLVR makes the old answer appear on fewer problems but more often on each: the number of problems with at least one old-answer response falls in most pairs (e.g.\ Qwen2.5-7B 109 to 75). Without the ten problems that contribute most, the point estimate of the old answer's RLVR ratio stays above 1 for Qwen2.5-Math-7B, Qwen2.5-7B, DeepSeek-Math and Oat-Zero (1.11--1.46) but not for ORZ, Llama, 14B and 32B (Appendix~\ref{app:extract}). In most pairs RLVR thus sharpens an existing per-problem tendency rather than spreading it to new problems.

\paragraph{GSM-Symbolic.} On 500 GSM-Symbolic instances \citep{mirzadeh2024gsm} the old answer's RLVR ratio is below 1 in all four SimpleRL pairs ($0.05$--$0.94\times$; upper 95\% bounds 0.40--1.93, resampling GSM8K templates, whose five instances share one old answer), as is that of a shuffled control, another problem's old answer ($0.07$--$0.82\times$), consistent with small-number answers not being distinctive.

\subsection{Our own RLVR training (Section~\ref{sec:causal})}

\paragraph{Training setup.} We run SimpleRL-Zoo's own training code (verl, GRPO) on Qwen2.5-1.5B with the authors' recipe for this model, as set in their released scripts \citep{simplerlcode}: the MATH level 3--5 training set (8{,}523 problems) with the plain Question/Answer prompt, 1{,}024 prompts $\times$ 8 rollouts per step, maximum response 8{,}192 tokens, mini-batch 256, learning rate $5\times10^{-7}$, KL loss $10^{-4}$, temperature 1.0, on one A100 80\,GB. Sequences are packed into micro-batches by token count, which changes throughput but not the gradients. The base model reproduces 46.5\% of the original problems verbatim. Before training it scores 29--31\% on MATH-500, against 29.6\% reported by the authors; by step 80--100 it scores 57--62\%, against 59.0\% for the released checkpoint. Checkpoints saved every 5 steps are evaluated every 10 steps exactly like the public models.

\paragraph{R0 and R1 in detail.} In both R0 seeds the old answer's RLVR ratio rises with training, from about $1.1\times$ at step 10 to $1.5$--$1.7\times$ by step 40, and stays there through step 60 in both seeds and through step 100 in seed 1 (Figure~\ref{fig:causal}; step 100: $1.60\times$, 95\% CI 1.07--2.24). Over the same steps the base model's most common other wrong answer falls to $0.5$--$0.7\times$ and the sibling answer stays near $1.0$--$1.1\times$, so the old-answer excess against the most common wrong answer grows to $2.2$--$2.7\times$ (e.g.\ R0 seed 1, step 100: 2.73, 1.53--4.84). Against the sibling answer the excess is $1.5$--$1.7\times$ in all four R0 and R1 runs (seed-1 runs at step 100, seed-2 runs at step 60), with intervals excluding 1 in two of them (R0 seed 2, R1 seed 1; Table~\ref{tab:extract}); against wrong answers of equal base frequency (Section~\ref{sec:public}) it is $1.61$--$1.89\times$ in the four runs at step 60. Under the strict extraction protocol the old-answer ratio ($1.96$--$2.11\times$ for R0) and the most-common excess are larger, while the excess against the sibling answer is slightly smaller ($1.4$--$1.6\times$; Table~\ref{tab:extract}); results are similar when truncated responses are dropped.

\paragraph{The random-reward control.} With a random reward (R2) the model learns nothing (accuracy on the modified versions 8.7\% $\to$ 9.7\%) and neither the old answer ($0.85$--$1.09\times$) nor the controls move. The rise of the old answer's RLVR ratio and of its excess against the most common wrong answer in R0 and R1 is therefore not a by-product of the training code, template or training problems. A random reward also leaves accuracy unchanged, so R2 alone cannot separate learning from correctness from changing accuracy; rising accuracy lowers the share of wrong answers in general, as the most-common control shows, so it cannot by itself raise the old answer's RLVR ratio. The random reward is a weaker control for the excess against equally common wrong answers: R2 shows a non-significant excess of $1.26\times$ (0.86--1.93) of its own, and the step-60 R0 and R1 runs exceed it by $1.34\times$ on average (0.81--2.08; Table~\ref{tab:freqreg}), so for that measure R2 does not separate learning from correctness from training as such. R2 is also a short run: random-reward gains reported for Qwen2.5-Math are attributed to GRPO's clipping bias and build up over 300 steps with eight gradient updates per rollout batch \citep{shao2025spurious}, whereas R2 runs 60 steps with four updates per step. It shows that under this recipe a random reward does not move the old answer, not that a random reward never can.

\paragraph{Stronger KL penalty.} Raising the KL penalty 100-fold (R3, one seed) slows learning only slightly (accuracy on the modified versions 26.6\% at step 60 against 28.2--28.8\% for R0) and the old answer still becomes more common: its RLVR ratio is $1.51\times$ (1.08--2.14) while the most-common control falls to $0.67\times$, an old-answer excess of $1.82\times$ (1.00--3.08), somewhat below R0's and with an interval that just includes 1. A KL penalty of this strength therefore does not prevent the old answer from becoming more common.

\subsection{Newly written problems (Section~\ref{sec:fresh})}

\paragraph{Excess against the most common wrong answer by pair.} Against the base model's most common other wrong answer, the pooled old-answer excess on the 260 newly written problems is $1.47\times$ (0.83--2.25), against $1.58\times$ (1.20--1.99) on the simple versions (Table~\ref{tab:fresh}; joint bootstrap, ratio $0.93\times$, 0.49--1.53), but the pairs split by base family. It is clearest for Qwen2.5-1.5B, where, on the held-out samples from which the excess is computed, RLVR removes the most common wrong answer almost entirely ($0.11$--$0.19\times$) while the old answer stays at $0.73$--$1.06\times$, in our own runs and in the released checkpoint alike. Over the six public pairs alone, the excess is clear on the simple versions ($1.54\times$, 1.16--1.96) but not on the 260 newly written problems ($1.08\times$, 0.57--1.63), although the difference between the two sets is not significant (ratio $0.70\times$, 0.36--1.16); we made this comparison without our own pair after seeing the data. The 260 newly written problems have no second modified version, so this rests on the most-common control, and an excess this large may partly reflect RLVR removing the base model's preferred error faster than any other: the regression for equally common wrong answers, which has far fewer informative answers on the 260 newly written problems, does not confirm it ($2.85\times$, 0.26--10.39). Against the most common wrong answer, the Qwen 7B pairs lie at $0.78$--$1.82\times$, each interval including 1. The two least contaminated bases (Section~\ref{sec:public}) show a larger excess on the simple versions than on the 260 newly written problems: DeepSeek-Math-7B $2.36\times$ (1.35--4.36) against $0.90\times$, Llama-3.1-8B $1.42\times$ (0.79--2.42, and $0.95\times$ on all of MATH-Perturb) against $0.62\times$. Pooled over these two, the excess is $1.83\times$ (1.24--2.68) on the simple versions and $0.75\times$ (0.42--1.19) on the 260 newly written problems (ratio $0.41\times$, 0.20--0.75); over the five Qwen pairs it is $1.49\times$ and $1.93\times$ (ratio $1.29\times$, 0.56--2.54). The regression for equally common wrong answers of Section~\ref{sec:public}, fitted without the sibling answer, shows the same pattern: pooled over the seven pairs, $1.63\times$ (1.11--2.14) on the simple versions and $1.21\times$ (0.40--1.92) on the 260 newly written problems (ratio $0.74\times$, 0.25--1.38; base-versus-base null on the 260 newly written problems $0.86$--$1.12\times$), and larger on the simple versions for DeepSeek-Math-7B ($2.20\times$ against $0.79\times$) and Llama-3.1-8B ($2.23\times$ against $0.68\times$). This split was made after seeing the Llama pair and is exploratory. For Llama-3.1-8B and DeepSeek-Math-7B, then, the old answer's excess is larger on the simple versions than on the 260 newly written problems.

\paragraph{The old answer's RLVR ratio by pair.} On the simple versions, the old answer's RLVR ratio is above 1 in six of seven pairs ($1.07$--$1.76\times$, significantly in three) and below 1 for ORZ ($0.45\times$); pooled, it is not significantly above 1 ($1.17\times$ under the joint bootstrap, 0.94--1.38; $1.28\times$ by meta-analysis, 0.93--1.76). On the 260 newly written problems it is significantly above 1 in no pair ($0.24$--$1.13\times$) and, pooled, below 1: $0.68\times$ under the joint bootstrap (0.39--0.88) and $0.73\times$ by meta-analysis (0.51--1.06). Pooled, the ratio of the 260 newly written problems to the simple versions is $0.58\times$ under the joint bootstrap (0.32--0.82) and $0.57\times$ by meta-analysis (Hartung--Knapp 0.43--0.76; $0.51$--$0.55\times$ when either of the two pairs sharing the Qwen2.5-Math-7B base is left out). The difference is largest for Llama-3.1-8B ($0.43\times$) and DeepSeek-Math-7B ($0.39\times$), whose bases find both sets hard (7\% and 19\% base accuracy on the 260 newly written problems, 3\% and 8\% on the original problems of MATH-Perturb), so the comparison is least confounded with difficulty there.

\paragraph{Difficulty matching.} For most Qwen bases the new problems are easier than the MATH-Perturb ones, and RLVR has fewer errors to remove on easy problems. We therefore fixed the following check before running it. For each pair we place every modified problem in one of seven bins of base-model accuracy, computed from base samples 1--8 of that problem, and reweight the new problems so that their distribution over the bins matches that of the simple versions; bins that occur in only one set are dropped, which removes at most 5 of the 260 new problems in any pair. We then recompute the two pooled ratios of the 260 newly written problems to the simple versions on samples 9--16, with the bin weights recomputed in every joint bootstrap draw. For the old answer's RLVR ratio, the ratio moves from $0.58\times$ to $0.56\times$ (0.32--0.83) and remains below 1 in six of the seven pairs; the exception is our own Qwen2.5-1.5B pair ($0.97$ to $1.28\times$). The ratio of the excess against the most common wrong answer moves from $0.93\times$ to $0.96\times$ (0.52--1.53). Matching on base-model accuracy thus leaves both conclusions unchanged: the old answer does not become more common on the new problems, and whether the relative effect remains there is unclear. Accuracy captures only one aspect of difficulty, so this does not rule out that the sets differ in other ways that matter.

\paragraph{Difficulty and familiarity.} The two problem sets differ in more than familiarity: in source and style, and in difficulty for most Qwen bases (base accuracy on the 260 newly written problems 49--68\% for the 7B bases and 26\% for Qwen2.5-1.5B, against 36--55\% and 11\% on the original problems of MATH-Perturb), which changes how many errors RLVR has to remove. To measure familiarity directly we score each original under its base model with Min-K\% \citep{shi2023detecting}, the mean log-probability of the 20\% least likely tokens. The Qwen bases find the original problems of MATH-Perturb far more familiar than the 260 newly written problems (Qwen2.5-7B $-2.06$ against $-3.87$; Qwen2.5-Math-7B $-2.09$ against $-4.52$; Qwen2.5-1.5B $-2.49$ against $-4.02$; Table~\ref{tab:familiarity}), but Llama-3.1-8B and DeepSeek-Math-7B do not ($-5.30$ against $-5.20$; $-5.06$ against $-4.78$), possibly because LLM-written text is itself predictable. Within MATH-Perturb, original problems in the top Min-K\% tercile show no larger effect than those in the bottom one (ratio of RLVR ratios $0.97\times$, 0.69--1.44; excess $0.91\times$, 0.44--1.86). For the Qwen pairs, familiarity is therefore consistent with the old answer becoming more common only on MATH-Perturb, but difficulty, source and style differ too and familiarity shows no dose--response within MATH-Perturb, so we do not claim it as the cause. For Llama-3.1-8B and DeepSeek-Math-7B, which reproduce almost none of the original problems of MATH-Perturb and are not measurably more familiar with them, the reason both effects are specific to MATH-Perturb is open; it may lie in source and style.

\paragraph{Near-duplicates.} We matched every newly written problem and its modified version against MATH (train and test), the four SimpleRL-Zoo training sets and Oat-Zero's training set (20{,}461 distinct problems) by character-level similarity (rapidfuzz ratio, 0--100), on the raw text and with every number masked. In 23 of the 260 pairs a problem scores at least 90 on either measure; all are standard MATH problem types with different numbers, such as the interior angle of a regular polygon. In two of them (pairs 150 and 205) the original's answer equals the matched MATH problem's answer, and in two others the modification's answer does. Excluding the 23 pairs, the old answer's pooled RLVR ratio on the 260 newly written problems is $0.61\times$ that on the simple versions (0.35--0.87), and the pooled excess against the most common wrong answer on the new problems is $1.49\times$ (0.86--2.30) over the seven pairs and $1.09\times$ (0.60--1.67) over the six public pairs; no pooled estimate changes by more than 0.04 (\texttt{bench/fresh\_dedup.py}).

\paragraph{Direct test of familiarity.} To test familiarity directly, we split the 260 newly written problems at random into halves A and B (130 each, stratified by subject) and continued pretraining of Qwen2.5-1.5B on the problems of half A only: each appears twice in web-like layouts, with one of the base model's own correct solutions where it had one (88 of 130) and with the answer alone otherwise, so that the model learns the problems without learning a new solution style (Appendix~\ref{app:c2}). By two measures, the extra pretraining makes half A about as familiar to this base model as the original problems of MATH-Perturb: verbatim prefix completion rises to 49\% on A against 11\% on B, the Min-K\% gap between the halves (1.56) matches the gap between the original problems of MATH-Perturb and the 260 newly written problems (1.54), and the old answer's share of responses to the modified versions is $1.52\times$ that on B (0.66--3.51; $1.27\times$ before injection). We then train the injected model with the R0 recipe for 60 steps (three seeds) and compare it with the uninjected R0 runs (Table~\ref{tab:c2}). After RLVR, by step 60 the old answer's RLVR ratio, against the injected base's held-out samples, is $0.29\times$ on half A (0.17--0.56) and $0.52\times$ on half B; over all samples the A/B share ratio, $1.52$ in the injected base, is $0.66$ after RLVR; relative to R0 the difference-in-differences is $0.86\times$ (0.21--4.32) for the old answer's RLVR ratio and $0.40\times$ (0.08--2.52) for its excess against the most common wrong answer. The injected model also learns more slowly (accuracy gain on the modified versions 23--27 points against 42--44 for R0), equally on the original problems and the modified versions. The interval of the difference-in-differences is too wide to tell whether familiarity makes the old answer more common, and because the injected model learns more slowly, the injected and uninjected runs are not matched in how far RLVR has progressed (Section~\ref{sec:fresh}).

\paragraph{Precision.} Old-answer responses are rare: 18--38 per base checkpoint among the 2{,}080 held-out responses to the modified versions of the 260 newly written problems, against 21--90 among 2{,}224 on the simple versions. Per-pair intervals on the 260 newly written problems are correspondingly wide.

\section{Robustness}
\label{app:extract}

\begin{table}[h]
\caption{Robustness of the old-answer effect to answer extraction and to problem concentration. Old: the old answer's RLVR ratio; Excess: old-answer excess against the base model's held-out most common wrong answer, as a ratio; Excess vs sibling: against the sibling answer (SimpleRL). SimpleRL: last box, else ``the answer is'', else last number; strict: no last-number fallback. Problems: number with at least one old-answer response (base, RL); w/o top 10: SimpleRL ratio without the ten problems contributing most hits.}
\label{tab:extract}
\centering
\small
\resizebox{\linewidth}{!}{\begin{tabular}{llllllll}
\toprule
Pair & Old (SimpleRL) & Old (strict) & Excess (SimpleRL) & Excess (strict) & Excess vs sibling & Problems & w/o top 10 \\
\midrule
SimpleRL Qwen2.5-Math-7B & 1.24 [1.07, 1.44] & 1.28 [1.09, 1.50] & 1.21 [0.82, 1.84] & 1.15 [0.75, 1.88] & 1.19 [0.89, 1.67] & 106$\to$99 & 1.18 \\
SimpleRL Qwen2.5-7B & 1.21 [0.96, 1.48] & 1.24 [0.98, 1.51] & 1.63 [1.11, 2.32] & 1.55 [1.01, 2.35] & 1.54 [1.08, 2.29] & 109$\to$75 & 1.11 \\
SimpleRL Llama-3.1-8B & 1.30 [0.89, 1.82] & -- & 0.95 [0.52, 1.55] & -- & 1.05 [0.61, 1.70] & 74$\to$55 & 0.78 \\
SimpleRL DeepSeek-Math-7B & 1.55 [1.16, 2.06] & -- & 2.15 [1.16, 3.89] & -- & 1.30 [0.83, 2.01] & 75$\to$92 & 1.43 \\
Oat-Zero Qwen2.5-Math-7B & 1.48 [1.18, 1.82] & 1.52 [1.21, 1.87] & 1.71 [1.08, 2.47] & 1.62 [0.97, 2.43] & 1.16 [0.73, 2.02] & 113$\to$77 & 1.46 \\
ORZ Qwen2.5-7B & 0.70 [0.46, 0.97] & -- & 2.11 [0.88, 3.93] & -- & 1.21 [0.68, 2.30] & 108$\to$45 & 0.36 \\
SimpleRL Qwen2.5-14B & 1.22 [0.90, 1.58] & 1.24 [0.93, 1.61] & 1.36 [0.83, 2.03] & 1.40 [0.87, 2.16] & 1.59 [1.06, 2.45] & 99$\to$62 & 0.92 \\
SimpleRL Qwen2.5-32B & 1.27 [0.88, 1.75] & 1.30 [0.90, 1.80] & 1.85 [1.04, 3.05] & 1.89 [1.09, 3.19] & 2.09 [1.30, 3.55] & 112$\to$61 & 0.87 \\
SimpleRL Qwen2.5-1.5B (released) & 1.66 [1.18, 2.32] & 2.02 [1.42, 2.82] & 2.82 [1.65, 4.65] & 2.92 [1.49, 5.91] & 1.44 [0.91, 2.26] & 99$\to$96 & 1.16 \\
R0 s1 step100 & 1.60 [1.07, 2.24] & 1.96 [1.36, 2.81] & 2.73 [1.53, 4.84] & 2.89 [1.48, 5.79] & 1.51 [0.90, 2.55] & 99$\to$83 & 1.05 \\
R0 s2 step60 & 1.73 [1.19, 2.40] & 2.11 [1.46, 2.95] & 2.16 [1.22, 3.66] & 2.64 [1.42, 5.26] & 1.61 [1.01, 2.64] & 99$\to$94 & 1.14 \\
R1 s1 step100 & 1.76 [1.28, 2.38] & 2.14 [1.52, 2.97] & 2.75 [1.57, 4.92] & 2.96 [1.57, 6.13] & 1.71 [1.06, 2.85] & 99$\to$103 & 1.16 \\
R1 s2 step60 & 1.60 [1.12, 2.23] & 1.93 [1.35, 2.79] & 2.45 [1.43, 4.42] & 3.12 [1.53, 6.20] & 1.62 [0.97, 2.72] & 99$\to$92 & 1.04 \\
R2 step60 & 1.09 [0.87, 1.35] & 1.13 [0.87, 1.47] & 1.11 [0.78, 1.59] & 1.02 [0.57, 1.80] & 0.99 [0.73, 1.33] & 99$\to$95 & 1.05 \\
\bottomrule
\end{tabular}}
\end{table}

\paragraph{Extraction.} SimpleRL-Zoo's protocol (last boxed expression, else ``the answer is'', else the last number) is the only one under which the responses of the Llama-3.1-8B, DeepSeek-Math-7B and ORZ base models, which rarely box, can be graded. The base and RLVR models of Llama-3.1-8B both almost never box (3\% and 0\% of responses to the modified versions), so both are read by the same fallback. The base models of DeepSeek-Math-7B and ORZ each box 34\% of these responses and their RLVR models 80\% and 82\%, so for these two pairs extraction and training change together. For the Qwen pairs and our own runs, whose base and RLVR models both box, a strict protocol without the last-number fallback changes the public 7--32B pairs little (old-answer ratios $+0.02$ to $+0.04$, old-answer excesses $-0.09$ to $+0.04$) and raises both measures for the released 1.5B checkpoint and the R0 and R1 runs (ratios by $0.33$--$0.38$, excesses by $0.10$--$0.67$; Table~\ref{tab:extract}); for the three non-boxing bases it reads almost no base answers and we do not report it. ORZ's base model gives the answer only in its \texttt{<answer>} tags, without a box, in 63\% of responses to the modified versions, where the last-number fallback misreads non-integer answers; reading the tag instead, as ORZ's reward does, raises its accuracy from 26.6\% to 28.8\% and the old-answer ratio from $0.70$ to $0.74\times$, and leaves the RLVR model, which boxes, unchanged.

\paragraph{Re-reading every response.} To check whether this asymmetry drives the pooled estimates, we re-read every response of the six public pairs with two other rules: (i) the last number of every response, boxed or not, the same reading for base and RLVR models; this rule is crude, misreading boxed fractions and roughly halving accuracy, so it is a conservative check; and (ii) a lenient rule: the last box, else ``the answer is'', else the last inline math expression, else the last number. Under the joint bootstrap, the old answer's RLVR ratio is $1.18\times$ (1.04--1.33) under the last-number rule and $1.29\times$ (1.14--1.44) under the lenient rule, against $1.21\times$ under SimpleRL's, and the excess against the sibling answer is $1.40\times$ (1.15--1.78) and $1.27\times$ (1.04--1.59), against $1.23\times$. The excess against the most common wrong answer, however, depends on the rule: $1.17\times$ (0.94--1.43) and $1.97\times$ (1.49--2.58), against $1.56\times$, because the most common wrong answer is itself chosen from the base model's extracted answers and changes with the rule. The pair most affected is DeepSeek-Math-7B ($1.23\times$, $2.15\times$ and $5.11\times$ under the last-number, SimpleRL and lenient rules), followed by ORZ ($0.74\times$, $2.11\times$ and $1.78\times$). The regression for equally common wrong answers (Appendix~\ref{app:freqreg}) gives an excess against equally common wrong answers of $1.20\times$ (1.00--1.41) under the last-number rule and $1.43\times$ (1.16--1.69) under the lenient rule, against $1.39\times$; under the last-number rule it does not exclude 1 after Bonferroni correction (0.97--1.46) (\texttt{bench/extract\_sensitivity.py}, \texttt{bench/freq\_regression.py}).

\paragraph{Rate among errors.} Table~\ref{tab:cond} counts the old answer among wrong answers only: the RLVR/base ratio of the old answer's share of wrong answers. It is larger than the old answer's RLVR ratio in every pair because RLVR removes 3.5--43\% of wrong answers, and it pools to $1.65\times$ (random-effects 95\% CI 1.34--2.03; prediction interval 1.05--2.59; $Q=11.8$, $I^2=58\%$).

\begin{table}[h]
\caption{RLVR/base ratio of the old answer's share of wrong answers (SimpleRL grading); all responses and excluding truncated responses.}
\label{tab:cond}
\centering
\tiny
\begin{tabular}{lrr}
\toprule
Pair & All responses & Finished responses \\
\midrule
SimpleRL, Qwen2.5-Math-7B & 1.65 [1.41, 1.92] & 1.49 [1.27, 1.74] \\
SimpleRL, Qwen2.5-7B & 1.58 [1.25, 1.93] & 1.56 [1.26, 1.92] \\
SimpleRL, Llama-3.1-8B & 1.35 [0.92, 1.89] & 1.15 [0.75, 1.69] \\
SimpleRL, DeepSeek-Math-7B & 1.68 [1.27, 2.26] & 1.82 [1.35, 2.52] \\
Oat-Zero, Qwen2.5-Math-7B & 2.24 [1.80, 2.74] & 1.79 [1.47, 2.15] \\
ORZ, Qwen2.5-7B & 1.23 [0.81, 1.69] & 1.91 [1.23, 2.64] \\
SimpleRL, Qwen2.5-14B & 1.80 [1.34, 2.33] & 1.74 [1.31, 2.28] \\
SimpleRL, Qwen2.5-32B & 2.22 [1.58, 3.03] & 2.16 [1.56, 2.98] \\
\bottomrule
\end{tabular}
\end{table}

\paragraph{Items and literal answers.} The two modified versions of the original problem dropped in Section~\ref{sec:setup} are excluded from all counts of the old answer. Only 27 of the 556 scored modified versions contain the old answer as a number or fraction in the text of the modified version, so a model could copy it from the prompt; excluding them changes the old answer's RLVR ratio little or raises it (the old answer's RLVR ratio on all modified versions $\to$ without them: SimpleRL Qwen2.5-Math-7B 1.24 $\to$ 1.21, DeepSeek-Math-7B 1.55 $\to$ 1.97, Oat-Zero 1.48 $\to$ 1.52, R1 seed 1 1.76 $\to$ 1.91).

\paragraph{Sampling temperature.} We evaluate at temperature 0.6 throughout. In a Qwen2.5-1.5B pilot (public checkpoints, boxed-only grading) the old answer's RLVR ratio was $2.5$ at temperature 1.0 and $1.9$ at 0.6, the latter on the 299 of 548 scored items that the temperature-0.6 base run completed; the lower temperature, if anything, lowers the old answer's RLVR ratio.

\paragraph{Multiple valid answers.} Five modified versions have several valid answers (e.g.\ ``36 or 90''); any one counts as correct. Treating them as single answers moves the old-answer ratio by at most 0.06 in the six public pairs and 0.12 in any pair.

\paragraph{Base-model template.}\label{app:template} Each base model is prompted with its RLVR model's training template, and Qwen2.5-Math-7B is weaker under the template than with the bare question \citep{liu2025understanding}. We therefore also sampled Qwen2.5-Math-7B with the bare question (16 samples at temperature 0.6, as throughout) and used it as the base of both its pairs. It solves 68.7\% of the original problems of MATH-Perturb, against 55.2\% with the SimpleRL template and 52.2\% with Oat-Zero's, and 76.6\% of the 260 newly written problems, against 64.3\% and 49.4\%. Because this base already gives the old answer more often, the old answer's RLVR ratio is lower (SimpleRL from $1.24$ to $0.98\times$, Oat-Zero from $1.48$ to $1.26\times$), but the controls' RLVR ratios fall with it and the excesses are similar or larger, except against the sibling answer for SimpleRL: against the sibling answer from $1.19$ to $1.06\times$ (0.77--1.54) and from $1.16$ to $1.29\times$ (0.87--2.09), against the most common wrong answer from $1.21$ to $1.45\times$ (1.00--2.08) and from $1.71$ to $1.77\times$ (1.05--2.79), and against equally common wrong answers (Appendix~\ref{app:freqreg}) from $1.21$ to $1.28\times$ (1.03--1.56) and from $1.56$ to $1.75\times$ (1.35--2.27). With both bases replaced, the primary pooled excesses over the six pairs are $1.23\times$ (1.01--1.55) against the sibling answer, $1.62\times$ (1.24--2.02) against the most common wrong answer and $1.43\times$ (1.18--1.70) against equally common wrong answers, against $1.23\times$, $1.56\times$ and $1.39\times$ in Table~\ref{tab:public}, and the old answer's pooled RLVR ratio is $1.13\times$ (1.00--1.26) against $1.21\times$.

\section{Regression for equally common wrong answers}
\label{app:freqreg}

For each modified version the candidates are the old answer, the sibling answer and every distinct wrong answer in the base model's samples 1--8, merged when math-verify finds them equivalent; answers equivalent to the new answer are dropped. A candidate's stratum is its count among base samples 1--8 (0, 1, 2, 3, 4+; the old and sibling answers can have count 0). Its counts $y_b$ and $y_r$ among base and RLVR samples 9--16 are modelled conditionally on $y_b+y_r$ as $y_r \sim \mathrm{Binomial}(y_b+y_r, p)$ with $\operatorname{logit} p = \log(n_r/n_b) + \beta_{\text{stratum}} + \beta_{\text{old}}\,\mathbf{1}[\text{old answer}] + \beta_{\text{sib}}\,\mathbf{1}[\text{sibling}]$, where $n_b$ and $n_r$ are the numbers of scored base and RLVR samples of the modified version, a conditional Poisson model in which each answer's base rate cancels, so $e^{\beta_{\text{old}}}$ is the old answer's RLVR/base rate ratio relative to equally common wrong answers and $e^{\beta_{\text{old}}-\beta_{\text{sib}}}$ that relative to the sibling answer at equal frequency. The fixed-effects variant adds an intercept per modified version (with a small ridge penalty). Candidates with $y_b+y_r=0$ carry no information and are dropped. Intervals resample original problems (the two modified versions of one original problem together), with one resample shared across pairs for pooling and contrasts. The null calibration uses the same splits as Section~\ref{sec:setup}: 6 of each base model's 16 samples play the role of samples 1--8, and the other 5 and 5 play base and RLVR model. When math-verify times out, the two answers are treated as different.

The model also gives the RLVR ratio of equally common wrong answers on their own: for a wrong answer it is $\exp(\beta_{\text{stratum}})$, so averaging $\beta_{\text{stratum}}$ over the strata of the old answers gives $0.89\times$ (0.76--1.03) over the six public pairs, against $1.24\times$ (1.04--1.43) for the old answer on the same rows (\texttt{bench/own\_ratios.py}). We do not use an earlier stratified-reweighting estimator of the excess against equally common wrong answers, because it showed an excess for the random-reward run R2 ($1.57\times$, 0.99--2.56), where none is expected; the regression gives $1.26\times$ (0.86--1.93) there (Section~\ref{sec:causal}).

\paragraph{Consistent wrong answers.} The old answer is what a model gets by solving the problem as if it had not been changed, a consistent error rather than a slip. As a rough proxy for consistent errors unrelated to the original problem, we keep only candidates that the base model gives in at least four of its samples 1--8, so that the old answer is compared only with wrong answers the base model gives as consistently; the rows of the six public pairs are fitted together, with one intercept per pair and an old-answer indicator. The old answer's excess is $1.33\times$ (1.06--1.60; Bonferroni 0.98--1.66), and $1.22\times$ (0.95--1.51) and $1.32\times$ (1.00--1.59) with thresholds of three and five samples; on the base-versus-base splits the estimator averages $1.02$--$1.03$. Under the last-number and lenient extraction rules of Appendix~\ref{app:extract} it is $1.26\times$ (1.05--1.46) and $1.27\times$ (1.04--1.50). The evidence is thin: at the threshold of four only 40 old answers on 26 problems qualify, 30 of them from the two Qwen2.5-Math-7B pairs and none from Llama-3.1-8B or DeepSeek-Math-7B. This analysis was added after seeing the main results and is exploratory (\texttt{bench/consistent\_control.py}).

\begin{table}[h]
\caption{Regression for equally common wrong answers. Top: base-versus-base null (50 random splits per base model, the splits of Section~\ref{sec:setup}; the true ratio is 1): mean estimate and, in parentheses, the share of 95\% intervals covering 1, for the old answer against equally common wrong answers (Old) and against the sibling answer at equal frequency (vs sibling), without and with problem fixed effects (FE). Middle: our own runs at step 60 against the random-reward run R2, paired by one problem resample. Bottom: the six public pairs pooled (equal-weight mean, joint problem bootstrap), leaving out one recipe at a time. Brackets: 95\% intervals.}
\label{tab:freqreg}
\centering
\small
\resizebox{\linewidth}{!}{\begin{tabular}{lrrrr}
\toprule
Null: base model (template) & Old & vs sibling & Old, FE & vs sibling, FE \\
\midrule
Qwen2.5-Math-7B (SimpleRL template) & 1.02 (84\%) & 1.03 (100\%) & 1.05 (90\%) & 1.17 (88\%) \\
Qwen2.5-7B (SimpleRL template) & 0.95 (92\%) & 1.01 (96\%) & 0.94 (94\%) & 1.04 (88\%) \\
Llama-3.1-8B & 0.99 (88\%) & 0.98 (96\%) & 1.07 (94\%) & 1.08 (92\%) \\
DeepSeek-Math-7B & 0.97 (98\%) & 0.96 (92\%) & 0.93 (98\%) & 0.81 (92\%) \\
Qwen2.5-Math-7B (Oat template) & 1.02 (98\%) & 1.01 (98\%) & 1.07 (94\%) & 1.07 (98\%) \\
Qwen2.5-7B (ORZ template) & 1.06 (94\%) & 1.06 (94\%) & 1.10 (90\%) & 1.12 (94\%) \\
Qwen2.5-1.5B & 0.89 (90\%) & 0.92 (88\%) & 0.90 (90\%) & 0.92 (90\%) \\
\midrule
Against R2 (random reward) & Old & vs sibling & & \\
\midrule
R0, seed 1 & 1.32 [0.74, 2.16] & 1.14 [0.62, 1.97] & & \\
R0, seed 2 & 1.50 [0.87, 2.36] & 1.09 [0.61, 1.90] & & \\
R1, seed 1 & 1.27 [0.73, 2.00] & 0.95 [0.53, 1.64] & & \\
R1, seed 2 & 1.28 [0.70, 2.15] & 1.14 [0.63, 2.04] & & \\
R3 (KL $\times$100) & 1.27 [0.74, 2.02] & 1.01 [0.56, 1.75] & & \\
Mean of R0 and R1 & 1.34 [0.81, 2.08] & 1.08 [0.63, 1.79] & & \\
\midrule
Six public pairs, pooled & Old & vs sibling & & \\
\midrule
All six (6) & 1.39 [1.14, 1.65] & 1.26 [0.98, 1.70] & & \\
Without SimpleRL (2) & 1.61 [1.16, 2.14] & 1.32 [0.81, 2.33] & & \\
Without Oat-Zero (5) & 1.36 [1.08, 1.65] & 1.25 [0.96, 1.65] & & \\
Without ORZ (5) & 1.34 [1.07, 1.62] & 1.25 [0.96, 1.63] & & \\
\bottomrule
\end{tabular}}
\end{table}

\section{Details of our own RLVR training}

\begin{table}[h]
\caption{Our own RLVR training: the old answer's RLVR ratio on MATH-Perturb (both modified versions, SimpleRL grading; problem-bootstrap 95\% CI), and below it the old-answer excess against the held-out most common wrong answer, as a ratio, for each checkpoint. Checkpoints that also appear in Table~\ref{tab:extract} show the same estimates.}
\label{tab:causal-ci}
\centering
\tiny
\begin{tabular}{lccccc}
\toprule
Run & Step 10 & Step 20 & Step 30 & Step 40 & Step 50 \\
\midrule
R0, seed 1 & 1.09 [0.86, 1.36] & 1.05 [0.82, 1.35] & 1.58 [1.11, 2.18] & 1.72 [1.21, 2.38] & 1.71 [1.23, 2.33] \\
\quad excess & 1.02 [0.73, 1.55] & 1.05 [0.66, 1.65] & 1.48 [0.85, 2.57] & 2.13 [1.31, 3.69] & 2.39 [1.44, 4.04] \\
R0, seed 2 & 1.12 [0.88, 1.40] & 1.26 [0.99, 1.64] & 1.45 [1.07, 2.01] & 1.67 [1.18, 2.33] & 1.72 [1.21, 2.34] \\
\quad excess & 1.10 [0.74, 1.73] & 1.35 [0.84, 2.24] & 1.90 [1.10, 3.23] & 2.20 [1.29, 3.77] & 2.12 [1.14, 3.91] \\
R1, seed 1 & 1.11 [0.88, 1.39] & 1.00 [0.76, 1.31] & 1.43 [1.13, 1.83] & 1.56 [1.09, 2.19] & 1.66 [1.18, 2.29] \\
\quad excess & 0.99 [0.67, 1.53] & 0.84 [0.50, 1.39] & 1.55 [1.04, 2.42] & 1.91 [1.13, 3.26] & 2.35 [1.44, 3.93] \\
R1, seed 2 & 1.07 [0.85, 1.32] & 1.23 [0.95, 1.56] & 1.70 [1.26, 2.24] & 1.65 [1.13, 2.31] & 1.63 [1.18, 2.25] \\
\quad excess & 1.16 [0.76, 1.70] & 1.00 [0.59, 1.65] & 1.99 [1.24, 3.22] & 2.22 [1.31, 3.71] & 2.56 [1.56, 4.42] \\
R2 (random reward) & 0.85 [0.71, 1.01] & 0.99 [0.83, 1.19] & 1.05 [0.87, 1.28] & 0.87 [0.67, 1.11] & 1.07 [0.87, 1.30] \\
\quad excess & 0.92 [0.70, 1.20] & 1.03 [0.76, 1.42] & 1.02 [0.77, 1.41] & 0.88 [0.61, 1.30] & 1.18 [0.81, 1.71] \\
R3 (KL $\times$100) & 1.11 [0.88, 1.39] & 1.13 [0.87, 1.49] & 1.42 [1.06, 1.85] & 1.61 [1.18, 2.21] & 1.58 [1.11, 2.22] \\
\quad excess & 0.96 [0.63, 1.42] & 1.11 [0.68, 1.68] & 1.35 [0.83, 2.24] & 1.78 [1.10, 3.05] & 2.09 [1.25, 3.74] \\
\midrule
Run & Step 60 & Step 70 & Step 80 & Step 90 & Step 100 \\
\midrule
R0, seed 1 & 1.60 [1.16, 2.21] & 1.64 [1.16, 2.31] & 1.50 [1.03, 2.17] & 1.74 [1.23, 2.49] & 1.60 [1.07, 2.24] \\
\quad excess & 2.68 [1.62, 4.60] & 2.17 [1.23, 3.80] & 2.31 [1.25, 4.29] & 2.78 [1.53, 4.74] & 2.73 [1.53, 4.84] \\
R0, seed 2 & 1.73 [1.19, 2.40] & -- & -- & -- & -- \\
\quad excess & 2.16 [1.22, 3.66] & -- & -- & -- & -- \\
R1, seed 1 & 1.69 [1.19, 2.35] & 1.68 [1.15, 2.33] & 1.62 [1.20, 2.25] & 1.56 [1.12, 2.18] & 1.76 [1.28, 2.38] \\
\quad excess & 2.40 [1.38, 4.12] & 2.06 [1.11, 3.55] & 2.58 [1.51, 4.48] & 2.05 [1.06, 3.60] & 2.75 [1.57, 4.92] \\
R1, seed 2 & 1.60 [1.12, 2.23] & -- & -- & -- & -- \\
\quad excess & 2.45 [1.43, 4.42] & -- & -- & -- & -- \\
R2 (random reward) & 1.09 [0.87, 1.35] & -- & -- & -- & -- \\
\quad excess & 1.11 [0.78, 1.59] & -- & -- & -- & -- \\
R3 (KL $\times$100) & 1.51 [1.08, 2.14] & -- & -- & -- & -- \\
\quad excess & 1.82 [1.00, 3.08] & -- & -- & -- & -- \\
\bottomrule
\end{tabular}
\end{table}

\paragraph{Infrastructure.} Each run used one Spot A100 80\,GB; preempted runs resumed from the last checkpoint (saved every 5 steps). During one incident (14--15 October, recorded in the cloud audit log) two replicas of R0 seed 1 (and briefly a third, preempted before saving any checkpoint) and of R1 seed 1 ran at the same time from the same checkpoint and seed. Only the last upload of each checkpoint file is kept, and the shards of every step were uploaded within 20 seconds of each other, so a checkpoint mixing replicas would need their uploads to coincide within those seconds; the R0 replicas started 7 minutes apart and the R1 replicas about 1.5 hours of training apart. Checkpoints of R0 seed 1 at steps 10--25 and of R1 seed 1 at steps 30--40 may come from either replica. Seed 2 of both conditions ran without incident and agrees with seed 1 (Figure~\ref{fig:causal}). Answers longer than 300 characters are scored wrong without parsing, and the reward's verification workers are capped at 6\,GB of additional address space; both guards were added after pathological expressions exhausted host memory in R3. They should change no score: MATH answers are far shorter than 300 characters, and runaway parses were already scored wrong on timeout. Runs started before the guards ran without them.

\section{Familiarity}

Table~\ref{tab:familiarity} gives the familiarity scores of Section~\ref{sec:fresh}.

\begin{table}[h]
\caption{Familiarity of the original problems under each base model: mean Min-K\% score ($k=20\%$; higher is more familiar) on the original problems of MATH-Perturb and on the 260 newly written problems (number of problems). Below: the old answer's RLVR/base ratio and its excess over the most common wrong answer, pooled over the six public pairs and the R0 and R1 runs (joint problem bootstrap, 95\% CIs), by within-base Min-K\% tercile of the original problems of MATH-Perturb, and the ratio of the top to the bottom tercile.}
\label{tab:familiarity}
\centering
\tiny
\begin{tabular}{lll}
\toprule
Base & MATH-Perturb & Newly written \\
\midrule
Qwen2.5-1.5B & -2.49 (278) & -4.02 (260) \\
Qwen2.5-7B & -2.06 (278) & -3.87 (260) \\
Qwen2.5-Math-7B & -2.09 (278) & -4.52 (260) \\
Llama-3.1-8B & -5.30 (278) & -5.20 (260) \\
DeepSeek-Math-7B & -5.06 (278) & -4.78 (260) \\
\midrule
Min-K\% tercile & Old answer, absolute & Excess vs most common \\
\midrule
Low & 1.35 [0.97, 1.74] & 1.94 [1.14, 3.13] \\
Middle & 1.15 [0.89, 1.40] & 1.74 [1.16, 2.53] \\
High & 1.31 [1.06, 1.57] & 1.76 [1.08, 2.78] \\
High / low & 0.97 [0.69, 1.44] & 0.91 [0.44, 1.86] \\
\bottomrule
\end{tabular}
\end{table}

\section{Probing when the answer is chosen}
\label{app:mechanism}

\begin{table}[h]
\caption{Stopping the reasoning early, eight responses per problem: mean log-likelihood margin of the old answer over the new answer after 25/50/75\% of each response, by final outcome (number of responses), and the RLVR$-$base difference at 25\% for responses ending on the old answer (problem bootstrap 95\% CI). Late reversal: share of responses ending on the old answer that favoured the new answer at 50\%. Qwen2.5-1.5B: the released SimpleRL checkpoint.}
\label{tab:trunc}
\centering
\tiny
\resizebox{\textwidth}{!}{%
\begin{tabular}{llllll}
\toprule
Pair & Model & Ends on old answer & Ends on other wrong & Ends correct & Late reversal \\
\midrule
Qwen2.5-Math-7B & base & +2.4/+3.1/+4.6 (183) & -0.5/-0.6/-0.6 (2606) & -2.4/-4.2/-6.6 (1555) & 23\% \\
 & RLVR & +4.1/+4.8/+6.7 (204) & -0.4/-0.9/-1.1 (1888) & -3.1/-5.1/-8.2 (2252) & 24\% \\
 & RLVR$-$base at 25\% & +1.64 [-0.57, +4.34] & & & \\
\midrule
Qwen2.5-7B & base & +3.5/+3.8/+4.8 (143) & -0.2/-0.4/-0.7 (2625) & -2.7/-3.6/-5.7 (1576) & 25\% \\
 & RLVR & +7.8/+8.5/+10.2 (169) & -0.1/-0.5/-1.1 (1955) & -3.5/-4.5/-7.2 (2220) & 14\% \\
 & RLVR$-$base at 25\% & +4.27 [+0.05, +8.94] & & & \\
\midrule
Llama-3.1-8B & base & +3.1/+3.3/+4.2 (53) & +0.2/+0.1/-0.0 (4127) & -3.3/-3.7/-4.8 (164) & 17\% \\
 & RLVR & +1.8/+1.6/+2.7 (75) & -0.0/-0.2/-0.4 (3977) & -3.0/-3.2/-5.8 (292) & 41\% \\
 & RLVR$-$base at 25\% & -1.30 [-3.70, +0.99] & & & \\
\midrule
DeepSeek-Math-7B & base & +2.1/+2.4/+3.3 (58) & -0.5/-0.5/-0.6 (4042) & -1.1/-1.4/-3.2 (244) & 33\% \\
 & RLVR & +1.2/+1.3/+2.9 (88) & -0.6/-0.7/-0.7 (3675) & -1.5/-2.4/-4.2 (581) & 34\% \\
 & RLVR$-$base at 25\% & -0.89 [-3.23, +1.27] & & & \\
\midrule
Qwen2.5-1.5B & base & +2.5/+3.1/+4.2 (69) & -0.3/-0.4/-0.4 (3905) & -2.5/-3.1/-4.6 (370) & 36\% \\
 & RLVR & +1.0/+1.3/+2.8 (121) & -0.5/-0.6/-1.0 (2955) & -2.1/-2.9/-4.8 (1268) & 50\% \\
 & RLVR$-$base at 25\% & -1.46 [-4.47, +1.53] & & & \\
\bottomrule
\end{tabular}}
\end{table}

This appendix gives the details of the three checks of Section~\ref{sec:mechanism}, on the four SimpleRL-Zoo 7--8B pairs and, for the third check, also on the released SimpleRL-Zoo Qwen2.5-1.5B pair.

\paragraph{The model reads the modified version.} We list the tokens (numbers, words of at least three letters, LaTeX commands) that occur in the modified version but not in the original problem, remove both answers and the final-answer span from each response, and check whether the response uses any of them. Pooled over the four pairs, 94--96\% of responses that end on the old answer do (87--99\% per model), close to the 95--97\% of correct responses. Responses giving the old answer do refer to the edited content.

\paragraph{Before reasoning, RLVR does not favour the old answer.} We append ``The final answer is \texttt{\textbackslash boxed\{}'' to each modified version and score the old answer, the new answer and an unrelated control answer, with no reasoning. RLVR raises the old answer relative to the control (log-likelihood margin shifts $+0.49$ to $+4.34$), and the new answer at least as much: it leaves the old answer's margin over the new answer unchanged or lower (shifts $-0.29$ to $-0.02$; significantly negative for Qwen2.5-Math-7B and Qwen2.5-7B, problem-bootstrap 95\% CIs excluding 0). Before it reasons, the RLVR model is more confident in problem-relevant answers but no more inclined toward the old answer.

\paragraph{Early in reasoning, RLVR does not favour the old answer.} Adapting the early-answering test of \citet{lanham2023faithfulness}, we truncate eight sampled responses per problem after 25\%, 50\% and 75\% of their tokens, append the same probe and compare the old and new answers, on the four pairs and the released SimpleRL Qwen2.5-1.5B checkpoint. Responses that end on the old answer favour it on average already at 25\% of their reasoning, for base and RLVR models alike (mean margin $+1.0$ to $+7.8$), and responses that end on the new answer favour it just as early. The average hides many reversals: 14--50\% of responses that end on the old answer favoured the new answer half-way (Table~\ref{tab:trunc}), and RLVR moves this share in both directions (Qwen2.5-7B 25\% to 14\%, Qwen2.5-1.5B 36\% to 50\%, Llama-3.1-8B 17\% to 41\%). The share of all responses that favour the old answer at 25\% is the same for base and RLVR models (41--47\%), and the RLVR$-$base difference in the early margin is significant only for Qwen2.5-7B ($+4.3$, 95\% CI $+0.05$ to $+8.9$).

These checks therefore do not show when, during reasoning, RLVR makes the old answer more common. RLVR does not make the model favour the old answer before reasoning or after the first quarter of its reasoning; it changes how often the model's reasoning ends on the old answer.

\section{Details of the direct test of familiarity}
\label{app:c2}

\paragraph{Injection.} The 260 newly written problems were split into halves A and B (seed 2026, stratified by subject). For each problem of half A we sampled solutions from Qwen2.5-1.5B and kept one correct solution where any existed (88 of 130); the other 42 problems were paired with a one-line answer. Each problem appeared twice, in two of four web-like layouts (e.g.\ ``Problem: \ldots\ Solution: \ldots''), for 260 documents. We ran full-parameter continued pretraining with MLX (32 iterations, batch 8, learning rate $10^{-5}$ with cosine decay and 10 warm-up steps, sequences up to 1{,}024 tokens). Variants trained on solutions written by Qwen2.5-Math-7B were rejected because they taught an answer format and raised MATH-500 accuracy to 29--41\% (against 8.5\% for the base under the same local protocol); the chosen variant, fixed before any RLVR run, gives 14.5\%, still above the base. In checks before RLVR, the problems of halves A and B have verbatim prefix-completion rates of 49\% and 11\% (base model: 3\% and 6\%) and mean Min-K\% scores of $-1.81$ and $-3.37$ (base: $-3.95$ and $-4.10$). B also became somewhat more familiar, so the A/B contrast understates the injection.

\paragraph{RLVR and evaluation.} The injected model was trained with the R0 recipe (Section~\ref{sec:causal}) for 60 steps, seeds 1--3, and evaluated at steps 30 and 60 on the 260 newly written problems and their modified versions with 32 samples per problem; the uninjected R0 runs (seeds 1 and 2, step 60) were evaluated the same way, the injected base with 32 samples and the uninjected base with 16. The most common other wrong answer is chosen on the first half of each base model's samples and scored on the second half and on all RLVR samples. Seeds are pooled by counts; intervals resample problems within each half, with the same draw for every checkpoint, so contrasts are paired.

\begin{table}[h]
\caption{Direct test of familiarity. Qwen2.5-1.5B continued-pretrained on the problems of half A of the 260 newly written problems (B never shown), then trained with the R0 recipe (3 seeds), against the uninjected base and R0 (2 seeds, step 60). Top: accuracy on the original problems and the modified versions and the old answer's share of all responses to the modified versions (\%), half A / half B, and the A/B ratio of that share. Bottom: RLVR/base ratios on held-out base samples for halves A and B, their A/B ratio, and the difference-in-differences against R0 (problem bootstrap within halves, 95\% CIs). Third block: accuracy gains (points), their A$-$B difference (without an interval for the originals), with the difference-in-differences against R0 for the modified versions.}
\label{tab:c2}
\centering
\tiny
\resizebox{\linewidth}{!}{\begin{tabular}{lllll}
\toprule
Checkpoint & Original acc.\ A / B & Modified acc.\ A / B & Old-answer share A / B & Share A/B \\
\midrule
Base & 25.4 / 26.1 & 22.6 / 23.6 & 1.59 / 1.25 & 1.27 [0.60, 3.00] \\
Base $\to$ R0, step 60 & 69.3 / 67.3 & 66.7 / 65.7 & 1.23 / 1.56 & 0.78 [0.24, 2.95] \\
Injected base & 29.2 / 21.0 & 20.9 / 18.8 & 3.22 / 2.12 & 1.52 [0.66, 3.51] \\
Injected $\to$ RLVR, step 30 & 39.8 / 33.8 & 30.0 / 31.4 & 2.10 / 1.56 & 1.34 [0.69, 2.69] \\
Injected $\to$ RLVR, step 60 & 52.8 / 47.4 & 43.6 / 46.1 & 0.83 / 1.25 & 0.66 [0.32, 1.45] \\
\midrule
RLVR/base & Half A & Half B & A/B & vs R0 (DiD) \\
\midrule
R0, old answer & 0.71 [0.26, 1.41] & 1.08 [0.27, 3.84] & 0.65 [0.12, 2.98] & -- \\
Injected step 30, old answer & 0.74 [0.47, 1.32] & 0.65 [0.39, 1.12] & 1.14 [0.57, 2.48] & 1.74 [0.38, 9.72] \\
Injected step 60, old answer & 0.29 [0.17, 0.56] & 0.52 [0.26, 1.08] & 0.56 [0.23, 1.43] & 0.86 [0.21, 4.32] \\
R0, excess vs most common & 5.98 [2.33, 12.92] & 4.63 [0.99, 19.25] & 1.29 [0.23, 6.88] & -- \\
Injected step 30, excess vs most common & 0.78 [0.45, 1.48] & 0.70 [0.41, 1.31] & 1.12 [0.52, 2.73] & 0.87 [0.17, 5.62] \\
Injected step 60, excess vs most common & 0.53 [0.27, 1.16] & 1.01 [0.47, 2.32] & 0.52 [0.18, 1.61] & 0.40 [0.08, 2.52] \\
\midrule
Gain (points) & Half A & Half B & A$-$B & vs R0 (DiD) \\
\midrule
R0, original problems & +43.9 [+38.5, +49.3] & +41.2 [+36.3, +46.1] & +2.7 & -- \\
R0, modified versions & +44.1 [+39.0, +49.1] & +42.1 [+36.6, +47.5] & +2.0 [-5.5, +9.6] & -- \\
Injected step 60, original problems & +23.7 [+19.1, +28.2] & +26.4 [+21.1, +31.3] & -2.8 & -- \\
Injected step 60, modified versions & +22.6 [+18.1, +27.2] & +27.3 [+22.4, +32.6] & -4.7 [-11.9, +2.1] & -6.7 [-14.6, +1.2] \\
\bottomrule
\end{tabular}}
\end{table}

\section{Manual inspection}
\label{app:manual}

Two LLM judges (Claude and ChatGPT) labelled 100 responses giving the old answer, 24--26 from each of the four SimpleRL 7--8B pairs (base and RLVR models), into six error types: problem read as the original, original method reused, answer pulled back to the original, coincidence, extraction error and other (agreement 64\%, Cohen's $\kappa$ 0.54). Both judges label ``answer pulled back'' most often (48 and 30 responses), followed by ``original method reused'' (18 and 19). Because the categories proved ambiguous, we report this only as qualitative context and base no claim on it.

\end{document}